\documentclass[letterpaper]{article} %
\usepackage{aaai2026}  %
\usepackage{times}  %
\usepackage{helvet}  %
\usepackage{courier}  %
\usepackage[hyphens]{url}  %
\usepackage{graphicx} %
\usepackage{natbib}  %
\usepackage{caption} %
\usepackage{algorithm}
\usepackage{algpseudocode}  
\usepackage{amsmath}
\usepackage{amssymb}
\usepackage{mathtools}
\usepackage{amsthm}
\usepackage{subcaption}
\usepackage[table]{xcolor}
\usepackage{colortbl}
\usepackage{multirow}
\usepackage{makecell}
\usepackage{subcaption}    
\usepackage{comment}
\usepackage{booktabs}
\usepackage{tablefootnote}
\usepackage{enumitem}

\theoremstyle{plain}
\newtheorem{theorem}{Theorem}
\newtheorem{proposition}{Proposition}
\newtheorem{lemma}{Lemma}
\newtheorem{corollary}{Corollary}
\theoremstyle{definition}
\newtheorem{definition}{Definition}
\newtheorem{assumption}{Assumption}
\theoremstyle{remark}

\newcommand{\eg}{\textit{e}.\textit{g}., }
\usepackage{newfloat}
\usepackage{listings}
\DeclareCaptionStyle{ruled}{labelfont=normalfont,labelsep=colon,strut=off} %
\floatstyle{ruled}
\newfloat{listing}{tb}{lst}{}
\floatname{listing}{Listing}
\title{Neural Collapse-Informed Initialization with Perturbation Injection \\ in Classification-based Metric Learning}
\author {
    Jinhee Park\textsuperscript{\rm 1}\textsuperscript{\rm 3}\thanks{These authors contributed equally.},
    Hee Bin Yoo\textsuperscript{\rm 2\raisebox{-0.25ex}{*}},
    Minjun Kim\textsuperscript{\rm 1},
    Byoung-Tak Zhang\textsuperscript{\rm 2},
    Junseok Kwon\textsuperscript{\rm 1}\thanks{Corresponding author},
}
\affiliations {
    \textsuperscript{\rm 1}Chung-Ang University, Korea\\ \textsuperscript{\rm 2}Seoul National University, Korea\\ \textsuperscript{\rm 3}Korea Electronics Technology Institute,  Korea\\
    iv4084em@cau.ac.kr, yooheebin@snu.ac, ekdh635@cau.ac.kr, btzhang@snu.ac.kr, jskwon@cau.ac.kr
}

\usepackage{bibentry}

\begin{document}

\maketitle

\begin{abstract}
Recent studies have revealed Neural Collapse (NC) in deep classifiers, where last-layer weights and features align into an equiangular tight frame (ETF), concentrating class information along  specific embedding directions. However, conventional fine-tuning typically disregards this structure, initializing task-specific classifier heads randomly. To explicitly leverage this phenomenon, we propose a simple yet effective method for metric learning: (1) initializing the classifier head along each class’s NC direction from a pretrained model to preserve the emergent structure, and (2) injecting small isotropic Gaussian noise during finetuning to boost generalization.
In addition, we provide a theoretical bound proving that our method explicitly reduces cumulative weight drift from the NC-initialization, compared to standard finetuning. This suggests that our method better preserves the pretrained model’s class-specific structure. Empirically, this structural preservation yields Recall@K gains: reduced weight drift correlates with better performance. Concurrent decreases in the Neural Collapse 1 (NC1) measure confirm that stronger intra‐class cohesion underlies these improvements. Furthermore, we validate the effectiveness of our method on class‐imbalanced benchmarks.
\end{abstract}

\section{Introduction}
\label{sec:intro}
Deep neural classifiers using softmax and cross-entropy loss exhibit a phenomenon called Neural Collapse (NC)~\cite{papyan2020prevalence}.
Class features converge to their means, forming a simple geometric structure known as an equiangular tight frame (ETF)~\cite{zhu2021geometric}. Moreover,
pretrained classifiers exhibit NC, which has been exploited in transfer learning for generalization bounds and transferability~\cite{galanti2022improved, li2022understanding, wang2023far}. However, despite these promising developments, this emergent geometry remains largely underutilized in downstream tasks such as deep metric learning.

\begin{figure}[t]
  \centering
  \begin{subfigure}[t]{0.49\linewidth}
    \centering
    \includegraphics[width=\linewidth]{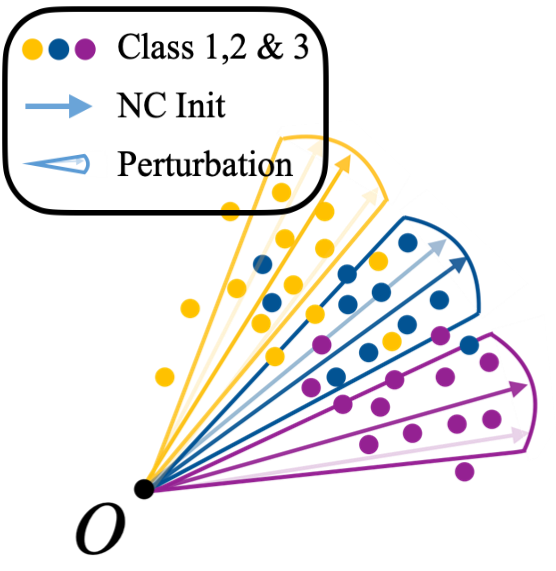}
    \caption{NC-Init with PI}
    \label{fig:sim_matrix}
  \end{subfigure}
\hfill
    \begin{subfigure}[t]{0.49\linewidth}
    \centering
    \includegraphics[width=\linewidth]{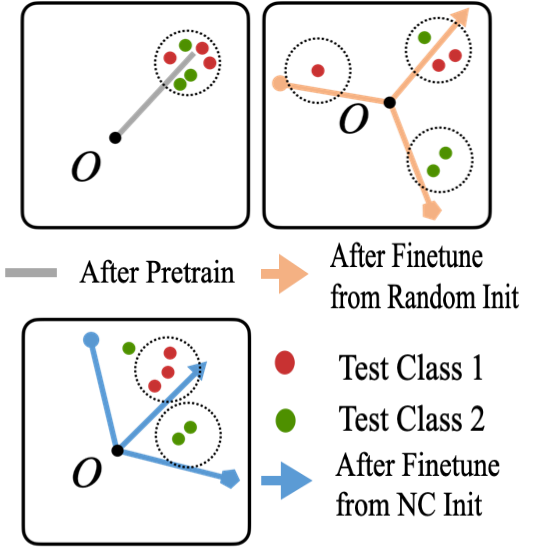}
    \caption{Motivational Illustration}
    \label{fig:motivation}
  \end{subfigure}
\caption{
  (a) \textit{Our Method}: Initializing with collapsed directions leverages transferable structure, while perturbations promote broader utilization of the feature space.
  (b) \textit{Motivation}: 
(Top left) Neural collapse leads pretrained features to converge along class-specific directions, resulting in feature collapse on fine-grained data.
(Top right) Random initialization misaligns feature representations, thereby underutilizing the transferable structure learned during pretraining.
(Bottom right) Our method preserves the transferable structure for coherent downstream
clustering.
}
  \label{fig:illustration}
\end{figure}
Metric learning~\cite{NIE2023529,YAN2023641,WANG2023443} aims to learn an embedding space where similar samples are close and dissimilar ones are far apart. This paradigm has been effectively applied to various tasks, including face recognition~\cite{yi2014deep, Liu_2017_CVPR}, image retrieval, and clustering~\cite{movshovitz2017no, kim2020proxy}. Among various approaches, proxy-based methods using classification loss offer strong performance in enhanced training stability and Recall@k~\cite{zhai2019classification}. %
This has shown effectiveness on fine-grained domain-specific datasets such as CUB~\cite{wah2011caltech} and CAR~\cite{krause20133d}, which are considered subsets of broader datasets like ImageNet~\cite{deng2009imagenet}.
Notably, metric learning typically builds on pretrained models trained on large‐scale broader datasets, whose final layers exhibit NC. %
However, this emergent geometry is rarely leveraged in metric learning, which still commonly rely on randomly initialized heads, while prior works have incorporated NC as an inductive bias during training~\cite{zhu2021geometric, yang2022inducing, kasarla2022maximum}.

To address this oversight, we analyze features extracted from fine‐grained datasets using a model pretrained on ImageNet, and report two key observations on how the collapsed features of the pretrained model are inherited:
\begin{itemize}
\item\textbf{Observation 1.} Intra-class Collapse: The embedded features from one class of the fine-grained dataset are already tightly concentrated into its class mean—a direct consequence of NC—even before additional finetuning.

\item\textbf{Observation 2.} Inter-class Collapse: Due to the nature of domain similarity of fine-grained dataset, the principal component of embeddings of different classes tend to exhibit high angular similarity.
\end{itemize}

These two observations motivate two key design principles in Fig.\ref{fig:illustration}(a).
\textit{First,} by initializing the downstream classifier head along the collapsed directions extracted from a pretrained backbone as Observation 1, we fully leverage the rich, transferable structure learned on large‐scale data. 
However, \textbf{NC-informed initialization} (NC‐Init) alone can leave embeddings confined to a narrow concentrated region, due to Observation 2.
\textit{Second,} to address this, we introduce small \textbf{Perturbation Injection} (PI) at each update.
This perturbation encourages exploration beyond the concentrated regions of the feature space, leading to more generalizable representations~\cite{he2019parametric, lim2021noisyfeaturemixup}.

We claim that our proposed method preserves transferable structure and induce coherent downstream clustering, as depicted in Fig.\ref{fig:illustration}(b). 
To support this, we empirically confirm that both the drift between initial and final weights (Table~\ref{table:eta_sigma}), indicating preservation of transferable structure, and the NC1 measure (Fig.~\ref{fig:nc1}), indicating coherent downstream clustering, are consistently reduced. Moreover, these reductions jointly correlate with improved Recall@k.

Moreover, we theoretically show in Theorem~\ref{main_thm} that the hyperparameter of our method  offer precise control over cumulative drift during finetuning. Specifically, small perturbations anchor the weights to the NC‐initialization, maximizing utilization of the pretrained information, whereas large perturbations allow for broader exploration of the feature space. 
This interpretable mechanism enables a controllable trade-off between preserving pretrained information and encouraging feature space exploration.

\noindent \textbf{Contributions and Novelty of Our Method} 
\begin{itemize}
  \item We propose a novel metric learning method that, for the first time, leverages and preserves the pretrained feature structure by initializing classifier weights along NC directions and introducing controlled perturbations.
  \item We derive a novel \emph{drift bound}, providing the first theoretical characterization of weight drift in metric learning. Our analysis shows that the proposed perturbation maintains strictly smaller deviation from pretrained weights compared to standard finetuning. 
  \item We empirically show that constrained drift promotes stronger intra-class cohesion, preserving pretrained feature geometry and boosting performance, confirming that maintaining pretrained geometry yields practical improvements in metric learning.
\end{itemize}

\section{Related Work} \label{sec:related}

\textbf{Metric Learning for Embedding Space Smoothing.}
Deep metric learning methods that smooth the embedding space for clustering include techniques based on GANs~\cite{lin2018deep}, approaches employing multiple proxies with importance scoring~\cite{qian2019softtriple}, ensemble methods~\cite{milbich2020diva}, and probabilistic methods using flow-based models~\cite{roth2022non}. Augmentation has also been applied through transformation in image space~\cite{fu2021deep}. Feature mixup~\cite{gu2021proxy, venkataramanan2021takes, ko2020embedding, kalantidis2020hard} allowed to use the embedding space continuously. 
In contrast, our method employs perturbation injection to smooth the embedding space, under the guiding principle of preserving as much of the pretrained model’s information as possible.
Inspired by noise injection~\cite{he2019parametric, lim2021noisyfeaturemixup}, which injects noise into network training, we apply small isotropic Gaussian perturbations. This NC-Init+Perturbation strategy faithfully preserves the pretrained model’s structural priors to smooth decision boundaries and boost metric learning performance.

\textbf{Neural Collapse.}
The NC phenomenon was first introduced in~\cite{papyan2020prevalence}. In~\cite{zhu2021geometric}, a geometric analysis of NC was conducted, and it was studied under normalized conditions in \cite{yaras2022neural}, demonstrating that NC also arises in a normalized softmax setting, like metric learning. In~\cite{kasarla2022maximum}, performance improvement and OOD stability were confirmed by incorporating NC as a weight-based inductive bias. More recent studies have extended NC to class-imbalanced learning and analyzed its dynamics under cross-entropy loss~\cite{zhang2025all, dang2024neural}, while others have examined NC’s role in transfer learning to derive generalization bounds and insights into transferability~\cite{galanti2022improved, li2022understanding, wang2023far}.

Unlike these methods, our approach introduces a novel weight initialization strategy for metric learning classifiers by leveraging the ETF properties of the pre-trained model.

\textbf{Weight Initialization.}
To stabilize and accelerate training, various weight initialization methods~\cite{balduzzi2017shattered, zhang2019fixup, schneider2022correlated} have been proposed, highlighting their importance. Random initialization of neural networks was introduced in~\cite{glorot2010understanding} and further refined in~\cite{he2015delving}, becoming widely used in computer vision research. As shown in~\cite{10.1007/978-3-030-30484-3_15,das2021datadriven,yam2002independent,duch1997initialization}, if the weights of the neural network represent data clusters, they are well-suited for classification tasks and can accelerate training. In particular, PCA-based initialization of neural networks was proposed in~\cite{8270079, krahenbuhl2015data, gan2015pca}. They attempted to initialize weights more uniformly to mitigate vanishing or exploding issues caused by miscalibrated weights.

\begin{figure*}[t]
        \begin{minipage}[t]{0.28\linewidth}
		\centering
		\includegraphics[width=\linewidth]{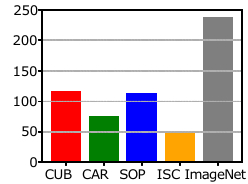}
		\subcaption{Intra-class variance}
        \end{minipage}
        \begin{minipage}[t]{0.28\linewidth}
		\centering
		\includegraphics[width=\linewidth]{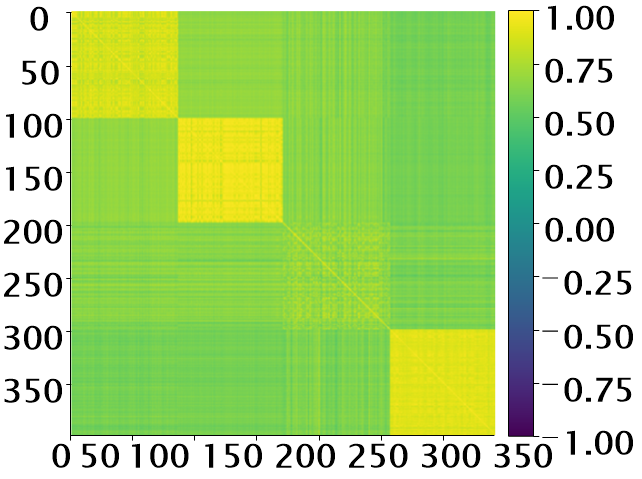}
		\subcaption{Class-mean cosine similarity}
	\end{minipage}
	\begin{minipage}[t]{0.21\linewidth}
		\centering
		\includegraphics[width=\linewidth]{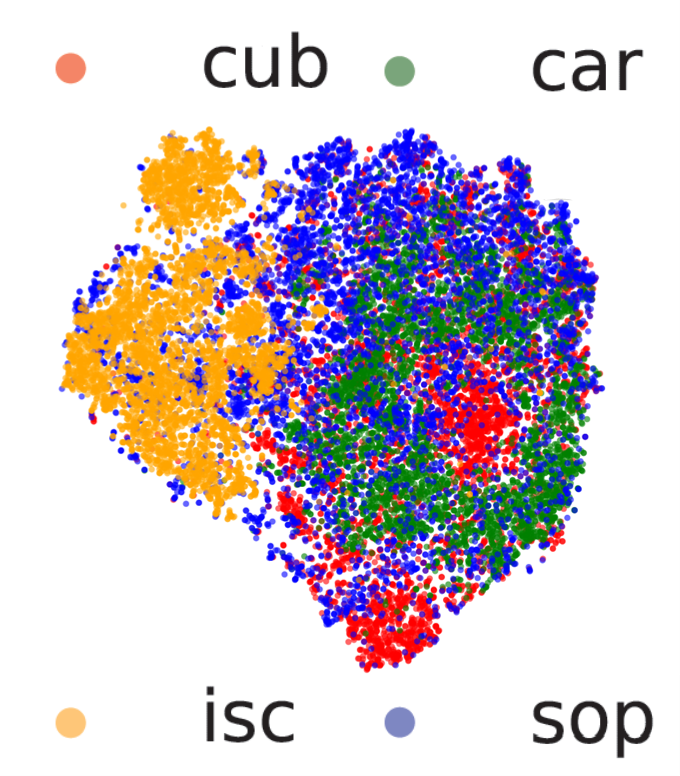}
		\subcaption{Random-init embeddings}
	\end{minipage} 
	\begin{minipage}[t]{0.21\linewidth}
		\centering
		\includegraphics[width=\linewidth]{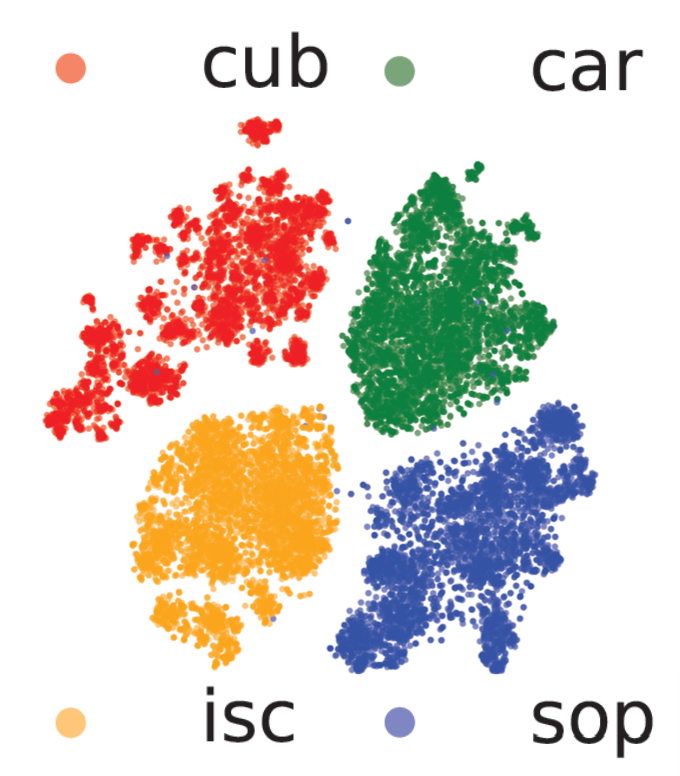}
		\subcaption{Pretrained embeddings}
	\end{minipage} 
\caption{\textbf{Characterization of metric-learning benchmark embeddings.} (a) Observation 1: Intra-class variance measured for each dataset and compared against that of ImageNet; (b) Observation 2: Cosine similarity heatmap of the first principal component from the pretrained model (indices 0–98: CAR, 99–198: CUB, 199–298: SOP, 299–398: ISC), showing strong intra-dataset coherence. (c-d) t-SNE produced by a randomly initialized and ImageNet-1K pretrained networks, respectively. } %
	\label{fig:embedding}
\end{figure*}

\section{Neural Collapse-Informed Initialization \\ with Perturbation Injection}\label{sec:methodology}

We introduce Neural Collapse-Informed Initialization (NC-Init) with Perturbation Injection (PI), a novel method that leverages the structure induced by the NC phenomenon to enhance class representation discriminability and improve the generalization performance of Deep Metric Learning (DML) models.
We first analyze NC in the features of fine‑grained datasets produced by a backbone pre‑trained on a large‑scale, general dataset. We then present our approach in detail and theoretically demonstrate that it better preserves the geometry of the pre-trained embedding.

\subsection{Analysis of the NC Phenomenon}\label{sec:embedding}
\begin{figure}[t]
  \centering
  \begin{subfigure}[t]{0.46\linewidth}
    \centering
    \includegraphics[width=\linewidth]{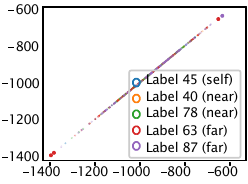}
    \caption{$f_0$}
    \label{fig:f_0}
  \end{subfigure}
  \hfill
  \begin{subfigure}[t]{0.48\linewidth}
    \centering
    \includegraphics[width=\linewidth]{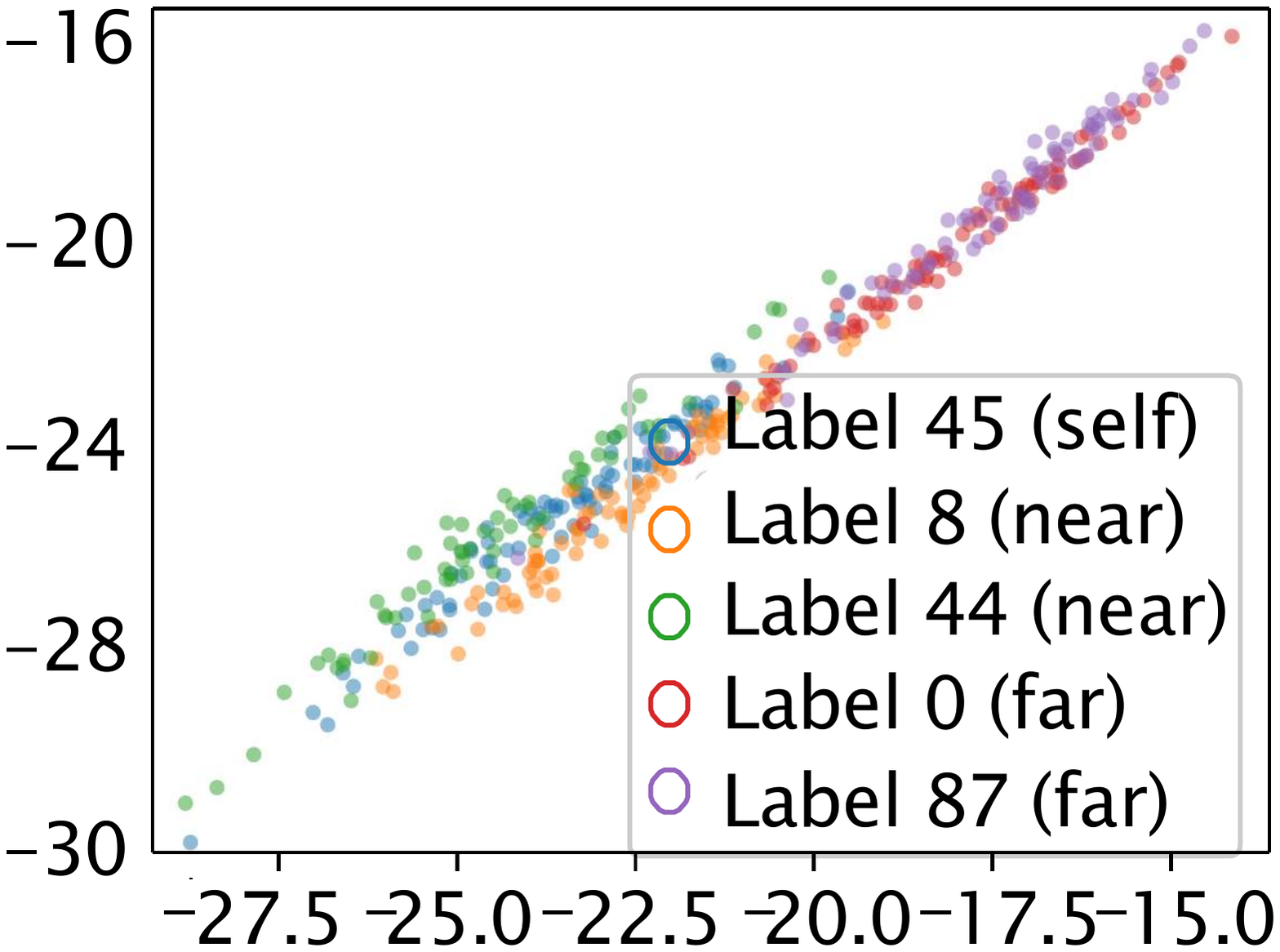}
    \caption{$f_1$}
    \label{fig:f_1}
  \end{subfigure}  
  \hfill
\caption{%
\textbf{Analysis on Principal Components Space.} We select a target class and extract features from it and the classes most similar and dissimilar to it. We then project features into the principal component space of the far classes for (a) the random network $f_0$ and (b) the pretrained network $f_1$, where $f_1$ exhibits both intra- and inter-class collapse.} %
  \label{fig:PC1}
\end{figure}

For our analysis in Figs.\ref{fig:embedding} and \ref{fig:PC1}, we used a ResNet-50 with random initialization and ImageNet 1K pretraining.
All experiments were executed on an NVIDIA RTX 3090, Intel Xeon 5218, and 128GB RAM with Ubuntu 18.04.

\paragraph{Observation 1: \textit{Intra-class collapse}}
Fig.\ref{fig:embedding}(a) shows the trace of average intra-class covariance measured for each dataset compared to ImageNet. Each dataset exhibits lower variance, indicating that the embedded class features in fine-grained datasets are already tightly concentrated around their class centroids before any additional finetuning.
\paragraph{Observation 2: \textit{Inter-class Collapse}}
Fig.\ref{fig:embedding}(b) presents a cosine similarity heatmap of the first principal component for each class feature. %
Fig.\ref{fig:embedding}(c)(d) visualizes t-SNE embeddings of a random initialized network and an ImageNet-pretrained network. The visualization confirms that the pretrained backbone already produces dataset-specific clusters before any finetuning, although the clusters are not yet separable at the class level.
These findings collectively indicate the presence of inter-class collapse.

This can be explained by the influence of the pretrained model: for example, if it includes a general class such as ``cat,'' and the fine-tuning dataset contains subclasses like ``Persian,'' ``Ragdoll,'' and ``Siamese,'' the resulting embeddings for these subclasses are likely to align along similar directions shaped by the original ``cat''. 
To further support this, we include prediction histogram by the ImageNet-pretrained model on the fine-grained datasets in Appendix. We observed that most samples are inferred to a few ImageNet classes that align with their domain.

\paragraph{Analysis on Principal Components Space}
We further investigate these phenomena on the principal components space from feature space of a randomly initialized model ($f_0$) and and an ImageNet‐pretrained model ($f_1$). 
We selected a target class (No. 45 in CAR) and defined near and far classes based on cosine similarity between their uncentered first principal components and that of the target class.
We construct a projection space using the first principal directions of far classes, expected to capture high between-class variance for analyzing class separability, motivated by Linear Discriminant Analysis.
Fig.\ref{fig:PC1} visualizes projections, mirroring the patterns observed in Fig.\ref{fig:embedding} (c)(d): the randomly initialized model ($f_0$) yields a scattered distribution, while The pretrained model ($f_1$) exhibits tight clustering with collapsed intra- and inter-class variance.
This PCA-based analysis further validates the NC-induced alignment and collapse in the embedding space.
Results on the remaining datasets, exhibiting similar trends are in the appendix.

\paragraph{Brief Discussion}
Through the preceding analyses, we confirmed that, given a domain-specific fine-grained dataset, the pretrained embeddings tend to align and collapse along specific directions.
Since these features inherently reflect the pretrained model's feature structure, we argue that randomly initializing a new classification head and fine-tuning distort the embedded features and degrade the underlying semantic information.
To preserve the NC-induced geometry, in the next section, we propose \textit{NC-Init with PI} for maintaining robust, smooth representations that generalize effectively.

\subsection{Proposed Method}\label{sec:NC init_perturbation}

We present our method, \textbf{NC‐Init+PI}, for metric learning, which explicitly leverages the pretrained neural collapse geometry.
\textbf{NC‐Init} initializes the classifier weights along equiangular tight‐frame directions derived from a pretrained model, effectively capturing the rich and transferable structure learned from large-scale data.
To prevent overfitting to the narrow region defined by NC-Init and to encourage broader feature exploration, \textbf{PI} injects small isotropic Gaussian noise at each update step.
We further derive a theoretical drift bound that guarantees limited cumulative weight drift from the NC-initialized parameters, indicating that our method preserves the pretrained structure while enabling robust and discriminative embedding learning.

\paragraph{Notations.}
We denote our features and labels of training set by \(\mathcal{D}=\{(\mathbf{x},y)\}\), where \(\mathbf{x}\in\mathbb{R}^d\) is the \(d\)-dimensional embedding, and \(y\in\{1,\dots,C\}\) is its class label. %
The final classification head consists of weights \(\{\mathbf{w}_1,\dots,\mathbf{w}_C\}\subset\mathbb{R}^d\), one for each class.%
We denote by \(w_c^T\) the weight after \(T\) noisy-gradient updates, and by \(w_c^*=\arg\min_w \mathcal{L}_{\rm NS}(w)\) the global optimum, where \(\mathcal{L}_{\rm NS}\) is the loss defined in Eq.\ref{eq:ns}.

\paragraph{NC-Init (Algorithm~\ref{alg:nc_init}).}  
We initialize classifier head \(w_c^0\) to the first principal component \(v_c\) of its pretrained embedding cluster. This NC‐informed initialization anchors the weights to meaningful directions, avoiding the abrupt and arbitrary shifts of features from random initialization, which can erode pretrained semantic information and cause feature degradation.

\paragraph{PI (Algorithm~\ref{alg:perturbation_injection}).}  
At each training step \(t\), we add isotropic Gaussian noise \(\varepsilon_t\) to the proxies before computing gradients:
\begin{equation}
\begin{split}
  &\widetilde w_c^t
  = w_c^t + \varepsilon_t,~~\varepsilon_t\sim\mathcal{N}(0,\sigma^2I),\\
  &w_c^{t+1}
  = w_c^t 
     - \eta\,\nabla \mathcal{L}_{\mathrm{NS}}\bigl(\widetilde w^t_c;\{x_i,y_i\}\bigr),
\end{split}
\end{equation}
where $\eta>0$ is the learning rate used in the gradient update.
Although the same \(\sigma\) is used across all classes, the NC-based initialization causes these small perturbations to have a larger relative effect on nearby classes than on distant ones. As a result, the proxies remain anchored to their pretrained directions while still adapting to task-specific adjustments, leading to better preservation of the pretrained structure and improved generalization.

\subsection{Theoretical Analysis}

NC‐Init mitigates the abrupt and semantically damaging shifts from random initialization, while PI promotes adaptation to downstream tasks. However, excessive noise in PI may cause weight drift similar to random finetuning, degrading embedding quality. 
We address this trade‐off by deriving a theoretical drift bound, showing that with properly chosen learning rate \(\eta\) and noise scale \(\sigma\), cumulative deviation from NC initialization is strictly lower than that from random initialization. This bound guarantees that our method preserves the pretrained model’s class‐specific geometry while permitting controlled feature refinement for downstream tasks.

\begin{definition}[Drift from Initialization]
To quantify the extent of drift from the initialized proxy $v_c$, we define the drift $D$ between the $v_c$ and a current weight $w_c$ as the squared $\ell_2$ distance $\|w_c - v_c\|^2$.  At initialization, $w_c^0 = v_c$, so
$D_{\rm init} = 0.$
Under our NC-Init+PI scheme, the drift after $T$ updates is
$D_{\rm PI}(T) $
which incorporates the expectation over the injected Gaussian noise $\varepsilon$.  Finally, we define
$D_{\rm grad} $
with $w_c^*$ is the global optimum obtained by standard fine-tuning. In summary, this can be compactly written as in
\begin{equation} \label{eq:dpi}
\begin{split}
  D_{\rm init} 
    &:= \|w^0_c - v_c\|^2 = 0,\\
  D_{\rm PI}(T) 
    &:= \mathbb{E}_\varepsilon\bigl[\|w^T_c - v_c\|^2\bigr], \,
  D_{\rm grad} 
    := \|w^*_c - v_c\|^2.
\end{split}
\end{equation}
\end{definition}

\begin{algorithm}[t]
  \caption{NC-Init}
  \label{alg:nc_init}
  \begin{algorithmic}[1]
    \Require Training set $\mathcal{D}$, classes $\mathcal{C}$, backbone $f_1$
    \For{$c\in\mathcal{C}$}
      \State $E_c \gets \{f_1(x)\mid (x,y)\in\mathcal{D},\,y=c\}$
      \State $v_c \gets \mathrm{PCA}_1(E_c)$
      \State $w_c^0 \gets v_c / \|v_c\|$
    \EndFor
    \State \Return $\{w_c^0\}$
  \end{algorithmic}
\end{algorithm}
\begin{algorithm} [t]
  \caption{Perturbation Injection}
  \label{alg:perturbation_injection}
  \begin{algorithmic}[1]
    \Require Proxies $\{w_c^t\}$, batch $\{(x_i,y_i)\}$, learning rate $\eta$, noise scale $\sigma$
    \For{$c\in\mathcal{C}$}
      \State $\varepsilon_{t,c} \sim \mathcal{N}(0,\,\sigma^2 I)$
      \State $\widetilde w_c^t \gets w_c^t + \varepsilon_{t,c}$
      \State $\hat w_c^t \gets \widetilde w_c^t / \|\widetilde w_c^t\|$
    \EndFor
    \State $\displaystyle \mathcal{L}_t \gets \frac{1}{N}\sum_i \mathcal{L}_{\mathrm{NS}}(\{\hat w_c^t\};x_i,y_i)$
    \For{$c\in\mathcal{C}$}
      \State $w_c^{t+1} \gets w_c^t - \eta\,\nabla_{w_c}\mathcal{L}_t$
    \EndFor
    \State \Return $\{w_c^{t+1}\}$
  \end{algorithmic}
\end{algorithm}

\begin{table*}[t]
\centering

\scriptsize{
\setlength{\tabcolsep}{5pt}
\renewcommand{\arraystretch}{0.8}
\begin{tabular}{l|l|l|cccc|cccc|cccc}
\toprule
\multirow{2}{*}{\rotatebox{90}{}} & \multirow{2}{*}{BB} & \multirow{2}{*}{Method} & \multicolumn{4}{c|}{CUB} & \multicolumn{4}{c|}{CAR} & \multicolumn{4}{c}{SOP} \\ 
& & & 1 & 2 & 4 & 8 & 1 & 2 & 4 & 8 & 1 & 10 & 100 & 1000 \\ 
\midrule
\multirow{24}{*}{\rotatebox{90}{ImageNet1K}} 
& \multirow{11}{*}{BN-I} 
& $\text{NS}_{1024}$\tablefootnote{Subscript specifies the embedding dimension (default 512).} \cite{zhai2019classification} & 62.2 & 73.9 & 82.7 & 89.4 & 87.9 & 93.2 & 96.2 & 98.1 & 74.7 & 88.3 & 95.2 & - \\ 
& & MS \cite{wang2019multi} & 65.7 & 77.0 & 86.3 & 91.2 & 84.1 & 90.4 & 94.0 & 96.5 & 78.2 & 90.5 & 96.0 & 98.7 \\ 
& & SoftTriple \cite{qian2019softtriple} & 65.4 & 76.4 & 84.5 & 90.4 & 84.5 & 90.7 & 94.5 & 96.9 & 78.3 & 90.3 & 95.9 & - \\ 
& & ProxyGML \cite{zhu2020fewer} & 66.6  & 77.6  & 86.4 & -    & 85.5  & 91.8  & 95.3  & -    & 78.0 & 90.6 & 96.2 & -  \\
& & DRML-PA \cite{zheng2021deep}  & 68.7  & 78.6  & 86.3 & 91.6 & 86.9  & 92.1  & 95.2  & 97.4 & 71.5 & 85.2 & 93.0 & -  \\
& & CircleLoss \cite{sun2020circle}& 66.7  & 77.4  & 86.2 & 91.2 & 83.4  & 89.8  & 94.1  & 96.5 & 78.3 & 90.5 & 96.1 & 98.6\\
& & DAM \cite{xu2021discrimination} & 69.1  & 79.8  & 87.2 & 91.8 & 86.9  & 92.1  & 95.3  & 97.9 &  -    & -    & -  & - \\
& & PADS \cite{roth2020pads}  & 66.6  & 77.2  & 85.6 & - & 81.7 & 88.3  & 93.0  & - & - & - & - & - \\
& & HIST \cite{lim2022hypergraph} & 69.7  & 80.0  & 87.3 & - & 87.4  & 92.5  & 95.4 & - & 79.6 & 91.0 & 96.2 & - \\
& & PA \cite{kim2020proxy} & 68.4 & 79.2 & 86.8 & 91.6 & 86.1 & 91.7 & 95.0 & 97.3 & 79.1 & 90.8 & 96.2 & 98.7 \\    
\cmidrule{2-15}
& \multirow{13}{*}{R50} 
& NS \cite{zhai2019classification} & 61.3 & 73.9 & 83.5 & 90.0 & 84.2 & 90.4 & 94.4 & 96.9 & 78.2 & 90.6 & 96.2 & - \\ 
& & $\text{Div\&Conq}_{128}$ \cite{sanakoyeu2019divide} & 65.9  & 76.6  & 84.4 & 90.6 & 84.6  & 90.7  & 94.1  & 96.5 & 75.9 & 88.4 & 94.9 & 98.1\\
& &$\text{MIC}_{128}$  \cite{roth2019mic} & 66.1 & 76.8 & 85.6 & - & 82.6 & 89.1 & 93.2 & - & 77.2 & 89.4 & 95.6 & - \\ 
& &  $\text{PADS}_{128}$ \cite{roth2020pads} & 67.3  & 78.0  & 85.9 & -    & 83.5  & 89.7  & 93.8  & -    & 76.5 & 89.0 & 95.4 & - \\
& & $\text{RankMI}_{128}$ \cite{kemertas2020rankmi} & 66.7  & 77.2  & 85.1 & 91.0 & 83.3  & 89.8  & 93.8  & 96.5 & 74.3 & 87.9 & 94.9 & 98.3\\
& & EPSHN \cite{xuan2020improved} & 64.9  & 75.3  & 83.5 & -    & 82.7  & 89.3  & 93.0  & -    & 78.3 & 90.7 & 96.3 & - \\
& & DiVA \cite{milbich2020diva}  & 69.2  & 79.3  & -    & -    & 87.6  & 92.9  & -     & -    & 79.6 & 91.2 & -    & - \\
& & IBC \cite{seidenschwarz2021learning} & 70.3 & 80.3 & 87.6 & \underline{92.7} & 88.1 & 93.3 & \underline{96.2} & \textbf{98.2} & 81.4 & 91.3 & 95.9 & - \\ 
& & HIST \cite{lim2022hypergraph} & \underline{71.4}  & \underline{81.1}  & \underline{88.1} & -    & \textbf{89.6}  & \textbf{93.9}  & \textbf{96.4}  & -    & 81.4 & 92.0 & 96.7 & - \\
& & HIER \cite{kim2023hier} & 70.1  & 79.4  & 86.9 & -    & 88.2  & 93.0  & 95.6  & -    & 80.2 & 91.5 & 96.6 & - \\
\cmidrule{3-15}
& & PA \cite{kim2020proxy} & 69.7 & 80.0 & 87.0 & 92.4 & 87.7 & 92.9 & 95.8 & 97.9 & - & - & - & - \\ 

\midrule

\multirow{8}{*}{\rotatebox{90}{ImageNet21K}} 
& \multirow{2}{*}{R50} 

 & PA (reproduced) & 81.8 & 88.5 & 92.9 & 95.7 & 86.8 & 92.4 & 95.5 & 97.5 & 81.8 & 92.6 & 97.1 & 99.0 \\ 

& & \cellcolor{gray!20}PA + Ours & \textbf{83.2} & \textbf{89.2} & \textbf{93.3} & \textbf{95.8} & \underline{89.2} & \underline{93.4} & \underline{96.2} & 97.8 & \textbf{82.1} & \textbf{92.7} & \textbf{97.2} & \textbf{99.1} \\ 
\cmidrule{2-15}
& \multirow{5}{*}{ViT} 
& HIER \cite{kim2023hier} & 85.7 & 91.3 & 94.4 & - & 88.3 & 93.2 & 96.1 & - & 86.1 & 95.0 & 98.0 & - \\ 
& & VPTSP-G \tablefootnote{It leverages LLM model.} \cite{ren2024learning} & \textbf{86.6} & \textbf{91.7} & \textbf{94.8} & - & 87.7 & 93.3 & 96.1 & - & 84.4 & 93.6 & 97.3 & - \\ 
& & DFML-PA \cite{wang2023deep} & 79.1 & 86.8 & - & - & \textbf{89.5} & 93.9 & - & - & 84.2 & 93.8 & - & - \\ 
\cmidrule{3-15}
& & HypViT \cite{ermolov2022hyperbolic} & 85.6 & 91.4 &  \textbf{94.8} & 96.7 & 86.5 & 92.1 & 95.3 & 97.3 & 85.9 & 94.9 & 98.1 & \textbf{99.5} \\ 
& &  \cellcolor{gray!20}HypViT + Ours &  \underline{85.9} &   \underline{91.5} &  \textbf{94.8} &  \textbf{96.8} & 88.5 & 93.2& 95.7 & 97.6 & \textbf{86.3} &\textbf{95.2}  & \textbf{98.2}  &  \textbf{99.5} \\ 
\bottomrule
\end{tabular} }
\caption{\textbf{Comparison on the CUB, CAR, and SOP datasets} in Recall@k. Pre-trained datasets are grouped first, followed by backbones and their respective methods. The best performance is boldfaced, while the second-best performance is underlined.}
\label{table:comparision_CNN_ViT_SOTA}
\end{table*}

\begin{definition}[Norm-Softmax loss]
\label{def_ns}
The Norm-Softmax loss for a single example \((\mathbf{x},y)\) is
\begin{equation}\label{eq:ns}
\begin{split}
  \mathcal{L}_{\rm NS}(w;\mathbf{x},y)
    &= -\log\frac{\exp\bigl((\tilde{\mathbf{x}}^\top\tilde w_y)/\tau\bigr)}
              {\sum_{c=1}^C\exp\bigl((\tilde{\mathbf{x}}^\top\tilde w_c)/\tau\bigr)},\\
  \text{where}\quad
    \tilde{\mathbf{x}} &= \frac{\mathbf{x}}{\|\mathbf{x}\|},\quad
    \tilde w_c         = \frac{w_c}{\|w_c\|},
\end{split}
\end{equation}
enforcing unit-norm on both embeddings and proxies, respectively. \(\tau>0\) is the temperature.
\end{definition}
\begin{assumption}[Regularity Conditions]
\label{assumption:regularity}
Let $L>0$ denote the Lipschitz‐gradient constant of $\mathcal{L}_{\rm NS}$, 
$\mu>0$ its PL constant, and $G>0$ an upper bound on its gradient norm.
\begin{subequations}
\begin{align}
  \|\nabla \mathcal{L}(u)-\nabla \mathcal{L}(v)\| &\le L\,\|u-v\|, 
    \tag{A1}\label{eq:A1}\\
  \tfrac12\,\|\nabla \mathcal{L}(w)\|^2 
    &\ge \mu\,\bigl(\mathcal{L}(w)-\mathcal{L}(v)\bigr), 
    \tag{A2}\label{eq:A2}\\
  \|\nabla \mathcal{L}_{\rm NS}(w)\| 
    &\le G.
    \tag{A3}\label{eq:A3}
\end{align}
\end{subequations}
\end{assumption}

\begin{theorem}[T-step Drift Upper Bound]
\label{main_thm}
Under Assumption \ref{assumption:regularity}, for any time step $T\ge1$, $\exists(\eta,\sigma)$ s.t. our PI drift satisfies:

\begin{equation}
\begin{split}
  D_{\rm PI}(T)
  &\;\le\;
    \frac{\eta^2G^2 + \eta\frac{L^2d\,\sigma^2}{\mu}}{\eta\mu}
    \Bigl(1 - (1-\eta\mu)^T\Bigr).
\end{split}
\end{equation}

\begin{equation}
\begin{split}
  \limsup_{T\to\infty}D_{\rm PI}(T)
  &\;\le\;
    R^2 < D_{\rm grad},\\
  \text{where}\quad
    R^2
    &= \frac{\eta\,G^2}{\mu}
      + \frac{L^2d\,\sigma^2}{\mu^2}.
\end{split}
\end{equation}
\end{theorem}

This suggest that despite the perturbations ($\sigma>0$), NC-Init+PI preserves the pretrained proxy directions more faithfully than pure-gradient training. Although our theoretical analysis focuses on classifier weights, the alignment between features and weights in the terminal phase of training suggests that similar conclusions hold for the feature representations. %

\begin{table}[!t]

  \centering
  \scriptsize
  \setlength{\tabcolsep}{8pt}
  \renewcommand{\arraystretch}{0.8}
  \begin{tabular}{l|l|l|cccc}
    \toprule
    \multirow{2}{*}{\rotatebox{90}{}} 
      & \multirow{2}{*}{BB} 
      & \multirow{2}{*}{Method} 
      & \multicolumn{4}{c}{ISC} \\ 
    & & & 1 & 10 & 20 & 30 \\ 
    \midrule
    \multirow{10}{*}{\rotatebox{90}{ImageNet1K}} 
      & \multirow{3}{*}{BN-I} 
        & $\text{NS}_{1024}$ & 86.6 & 97.0 & 98.0 & 98.5 \\ 
      & & MS      & 89.7 & 97.9 & 98.5 & 98.8 \\ 
      & & PA      & 91.5 & 98.1 & 98.8 & –    \\ 
    \cmidrule{2-7}
      & \multirow{6}{*}{R50} 
        & NS               & 88.6 & 97.5 & 98.4 & 98.8 \\ 
      & & $\text{Div\&Conq}_{128}$   & 85.7 & 95.5 & 96.9 & 97.5 \\ 
      & & $\text{MIC}_{128}$         & 88.2 & 97.0 & –    & 98.0 \\ 
      & & EPSHN           & 87.8 & 95.7 & 96.8 & –    \\ 
      & & IBC             & \textbf{92.8} & \textbf{98.5} & \textbf{99.1} & – \\ 
      & & HIER            & 92.4 & \underline{98.2} & \underline{98.8} & – \\ 
    \midrule
    \multirow{6}{*}{\rotatebox{90}{ImageNet21K}} 
      & \multirow{2}{*}{R50} 
        & PA (reproduced)  & 92.0 & 98.2 & 98.8 & 99.1 \\ 
      & & \cellcolor{gray!20}PA + Ours 
                         & \underline{92.5} & \underline{98.2} & \underline{98.8} & \underline{99.1} \\ 
    \cmidrule{2-7}
      & \multirow{4}{*}{ViT} 
        & HIER            & \underline{92.8} & \textbf{98.4} & \textbf{99.0} & –    \\ 
      & & VPTSP-G         & 91.2 & 97.6 & 98.4 & –    \\ 
      & & HypViT          & 92.5 & 98.3 & 98.8 & \underline{99.1} \\ 
      & & \cellcolor{gray!20}HypViT + Ours
                         & \textbf{92.9} & \textbf{98.4} & \textbf{99.0} & \textbf{99.2} \\ 
    \bottomrule
  \end{tabular}
  \caption{\textbf{Comparison on the ISC dataset} in Recall@k.}
  \label{table:comparision_ISC_only}
\end{table}

\section{Experiments} \label{sec:experiments}

We followed the standard protocol in DML~\cite{oh2016deep} to evaluate the effectiveness of the proposed method. The experiments were conducted on widely used metric learning benchmark datasets, including Caltech-UCSD Birds (CUB)~\cite{wah2011caltech}, CARS196 (CAR)~\cite{krause20133d}, Stanford Online Products (SOP)\cite{oh2016deep}, and InShop Cloths (ISC)~\cite{liu2016deepfashion}.
We selected several baseline methods and evaluated the proposed NC-init and PI techniques by applying them to these baselines. Specifically, we chose Proxy Anchor (CNN-based) and HypViT (ViT-based) as baselines due to their relatively few hyperparameters and strong reproducibility, making them well-suited for evaluation.

To ensure a fair comparison, all baseline hyperparameters, including the optimizer, embedding size, and pooling type, were kept consistent across experiments. For Proxy Anchor, all experimental settings remained identical to the baseline, except for the hyperparameters ($ \eta, \sigma$) introduced in the proposed method. In contrast, HypViT required additional modifications. Since the baseline lacks a pre-softmax layer corresponding to class weights, we added a head to the ViT model to incorporate class weights initialized by our proposed NC-Init. Additionally, we introduced a NormSoftmax loss with perturbations applied to the class weights, complementing HypViT's original pairwise cross-entropy loss to effectively learn class weights during training.
To demonstrate how effectively our proposed method leverages the pre-trained dataset, we also compared Proxy Anchor with a ResNet50 backbone pre-trained on ImageNet-21K. By analyzing the difference between the reproduced baseline results and the outcomes of our proposed method in this setting, we highlight the effectiveness of our approach in utilizing the advantages of pre-trained models.

The dataset‐specific hyperparameters (warmup learning rate $\eta$, perturbation noise $\sigma$) were set as follows: for CUB, ($\eta, \sigma$) = (0.001, 0.01); for CAR, (0.005, 0.0001); for SOP,  (0.005, 0.0001), and for ISC, (0.005, 0.001).

\begin{table}[t]
  \centering

  \scriptsize
  \setlength{\tabcolsep}{6pt}
  \renewcommand{\arraystretch}{0.8}

  \begin{tabular}{c|cc|cc|cc}
    \toprule
    \multicolumn{7}{c}{\bfseries CUB} \\
    \midrule
    \multirow{2}{*}{$\eta$}
      & \multicolumn{2}{c|}{Baseline}
      & \multicolumn{2}{c|}{NC-Init only}
      & \multicolumn{2}{c}{NC-Init+PI} \\
    & Drift & R@1 & Drift & R@1 & Drift & R@1 \\
    \midrule
    $1\times10^{-4}$ 
      & 2.0106 & 81.18 & 0.1214 & 80.33 & 0.0878 & 80.55 \\
    $5\times10^{-4}$ 
      & 2.0154 & 81.63 & 0.3218 & 82.14 & 0.3257 & 82.34 \\
    $1\times10^{-3}$
      & 2.0146 & 81.75 & 0.5146 & 82.70 & 0.5512 & 83.23 \\
    $5\times10^{-3}$
      & 2.0210 & 81.85 & 1.1606 & 82.48 & 1.1609 & 82.48 \\
    \bottomrule
  \end{tabular}

  \begin{tabular}{c|cc|cc|cc}
    \toprule
    \multicolumn{7}{c}{\bfseries CAR} \\
    \midrule
    \multirow{2}{*}{$\eta$}
      & \multicolumn{2}{c|}{Baseline}
      & \multicolumn{2}{c|}{NC-Init only}
      & \multicolumn{2}{c}{NC-Init+PI} \\
    & Drift & R@1 & Drift & R@1 & Drift & R@1 \\
    \midrule
    $1\times10^{-4}$ 
      & 2.0047 & 81.68 & 0.1620 & 80.25 & 0.1615 & 80.62 \\
    $5\times10^{-4}$ 
      & 2.0112 & 83.22 & 0.3490 & 84.81 & 0.3496 & 84.90 \\
    $1\times10^{-3}$
      & 2.0164 & 84.28 & 0.5500 & 86.11 & 0.5502 & 86.34 \\
    $5\times10^{-3}$
      & 2.0275 & 86.80 & 1.1896 & 88.70 & 1.1912 & 89.15 \\
    \bottomrule
  \end{tabular}
  \caption{\textbf{Comparison of three configurations of our method}—baseline, NC-Init only, and NC-Init+PI—across different warm‐up LR \(\eta\) on the CUB and CAR datasets.}
  \label{table:eta_sigma}
\end{table}

\subsection{Comparison with Other DML Methods}

Tables \ref{table:comparision_CNN_ViT_SOTA} and \ref{table:comparision_ISC_only} compare the proposed method with other state-of-the-art approaches across the CUB, CAR, SOP, and ISC datasets. Table \ref{table:comparision_CNN_ViT_SOTA} focuses on CNN-based and ViT-based methods evaluated on the CUB, CAR, and SOP datasets, while Table \ref{table:comparision_ISC_only} highlights results of the ISC dataset. To facilitate comparison, methods were grouped into CNN-based and ViT-based categories. Within each group, the best-performing result was highlighted in \textbf{boldface} and the second-best result in \underline{underlined}.

\begin{figure}[t]
  \centering
  \begin{subfigure}[b]{\linewidth}
    \centering
    \includegraphics[width=0.9\linewidth]{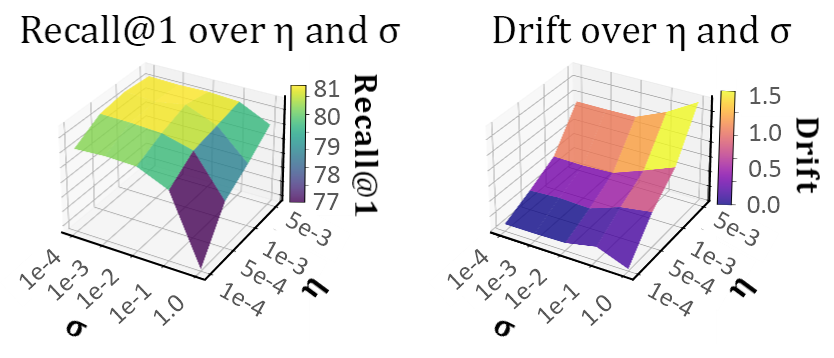}
    \label{fig:drift_vs_recall_scatter_cub}
  \end{subfigure}
  \caption{\textbf{Recall@1 vs. Drift} over the grid of warm-up LR \(\eta\) and PI noise levels \(\sigma\) on CUB datset.}
  \label{fig:drift_vs_recall_scatter_cub_car}
\end{figure}

In the CUB dataset, our method, \colorbox{gray!20}{PA + Ours}, combined with PA and ImageNet-21K pre-training, achieved the highest performance among CNN-based methods. It surpasses the second-best method, HIST, by a substantial margin of 11.8 pts in Recall@1 (83.2\% vs. 71.4\%). While the use of ImageNet-21K as a pre-training dataset significantly contributed to the performance gains, the additional improvement of  1.4\% over the baseline PA (PA (reproduced)) shows that our method not only benefits from a larger pre-trained dataset but also effectively enhances generalization.
For ViT-based methods, the proposed \colorbox{gray!20}{HypViT + Ours} achieved the second-highest performance, with Recall@1 of 85.9. The best performance was recorded by VPTSP-G (86.6), a method that uses prompts. In contrast to the added complexity and information of VPTSP-G, our approach maintains a simpler architecture and delivers competitive performance.

When the proposed method is applied to PA trained on ImageNet-21K, performance increases by 2.4\% (from 86.8 to 89.2 in Recall@1), resulting in the second-highest score among CNN-based methods. 
Additionally, for \colorbox{gray!20}{HypViT + Ours}, a 2\% improvement in Recall@1 was observed on the CAR dataset, increasing from 86.5 to 88.5 compared to the baseline HypViT. The substantial performance boost in CNN backbones indicates that \textit{the proposed method effectively mitigates the limitations of using a larger pre-trained dataset, possibly by improving alignment and regularization effects.}

On SOP, our method boosted Recall@1 from 81.8 to 82.1 (+0.3\%) for PA and from 85.9 to 86.3 (+0.4\%) for HypViT, achieving the best results in each category. On ISC, it improved Recall@1 by 0.5\% (92.0$\rightarrow$92.5) for PA and by 0.4\% (92.5$\rightarrow$92.9) for HypViT, ranking second among CNNs and first among ViTs—demonstrating consistent effectiveness across architectures.

\subsection{Ablation Study on the Proposed Method}

The proposed method begins with a \emph{warmup} stage, during which the pretrained backbone is frozen—except for its batch normalization layers—and only the newly added embedding projection and proxy weights are trained using a learning rate \(\eta\) and PI noise \(\sigma\). After the warmup phase, the entire network is unfrozen and trained using the baseline learning rate schedule. 

In this ablation study, we varied the \emph{warmup} learning rate (warmup LR) \(\eta\) and the PI noise \(\sigma\), while keeping the main-training schedule fixed.
We performed a sweep over the following hyperparameters:
$\eta \in \{0.0001,\allowbreak\ 0.0005,\allowbreak\ 0.001,\allowbreak\ 0.005\}$, 
$\sigma \in \{0,\allowbreak\ 0.0001,\allowbreak\ 0.001,\allowbreak\ 0.01,\allowbreak\ 0.1,\allowbreak\ 1.0\}$
and evaluated each configuration by measuring the final proxy drift
$D_{\rm PI}(T)$ in Eq.\ref{eq:dpi} after the warmup stage, along with the Recall@1 on the CUB and CAR datasets.
In addition, we evaluated the contributions of each component: NC-Init and PI.

\paragraph{Analysis on drift and clustering.}
Table \ref{table:eta_sigma} presents the proxy drift and Recall@1 for each warmup LR \(\eta\), evaluated under three configurations: the random‐initialization baseline (no PI), NC-Init only (\(\sigma=0\)), and NC-Init + PI with \(\sigma=10^{-2}\) on CUB and \(\sigma=10^{-4}\) on CAR. Once NC-Init is applied with a suitably chosen warm-up \(\eta\), proxy drift sharply decreases from approximately 2.0 to within the range [0.1, 1.2]. This result empirically supports our theoretical claim that NC-Init aligns proxies closely with their pretrained NC directions. Adding PI on top of NC-Init yields drift values comparable to NC-Init alone—except for a slight increase at the smallest \(\eta\)—while consistently improving Recall@1 for all but the smallest \(\eta\) setting on both datasets. These findings suggest that PI offers a modest yet consistent enhancement in retrieval performance without significantly disrupting the NC alignment preserved by NC-Init.

\begin{figure}[t]
  \centering
  \begin{subfigure}[t]{0.32\linewidth}
    \centering
    \includegraphics[width=\linewidth]{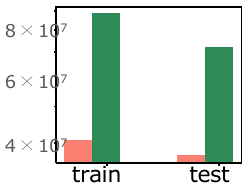}
     \caption{\centering {CUB:Intra-class}}
    \label{fig:cub_intra}
  \end{subfigure}
  \begin{subfigure}[t]{0.32\linewidth}
    \centering
    \includegraphics[width=\linewidth]{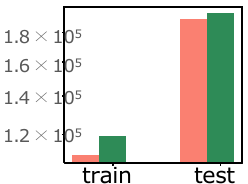}
    \caption{\centering CUB:Inter-class}
    \label{fig:cub_inter}
  \end{subfigure}
  \begin{subfigure}[t]{0.32\linewidth}
    \centering
    \includegraphics[width=\linewidth]{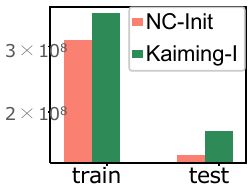}
    \caption{CUB:NC1}
    \label{fig:cub_nc1}
  \end{subfigure}

  \caption{\textbf{Intra-/inter-class variances and NC1} for CUB.}
  
  \label{fig:nc1}
\end{figure}

\paragraph{Hyperparameter vs. performance.}
Fig.\ref{fig:drift_vs_recall_scatter_cub_car} presents the complete surfaces of Recall@1 and drift over the \((\eta,\sigma>0)\) grid.  The performance surface indicates that Recall@1 is maximized when moderate to large warm-up learning rates are paired with small noise magnitudes. The corresponding drift surface shows that this performance peak coincides with an intermediate level of drift—neither minimal nor excessive. These findings support the conclusion that optimal performance in metric learning arises from a balance between preserving pretrained geometric structure and allowing sufficient adaptation. This balance can be effectively tuned via the warm-up learning rate and perturbation. %

\paragraph{Analysis on intra/inter covariance.}
Fig.\ref{fig:nc1} reports the trace of intra-class covariance, inter-class covariance, and the NC1 metric (capturing the relative intra-class variance normalized by inter-class variance ~\cite{papyan2020prevalence}) for CUB. Compared to a random‐init baseline, NC‐Init+Perturbation achieves a modest reduction in inter‐class variance but, crucially, a much larger decrease in intra‐class variance, indicating tighter class cohesion. Consequently, the NC1 for our method are lower, demonstrating enhanced class separability with tighter class cohesion.

\subsection{Effects: Classifier-Weight Analysis}
    \begin{figure}[t]
  \centering
  \begin{subfigure}[t]{0.48\columnwidth}
    \centering
    \includegraphics[width=\linewidth]{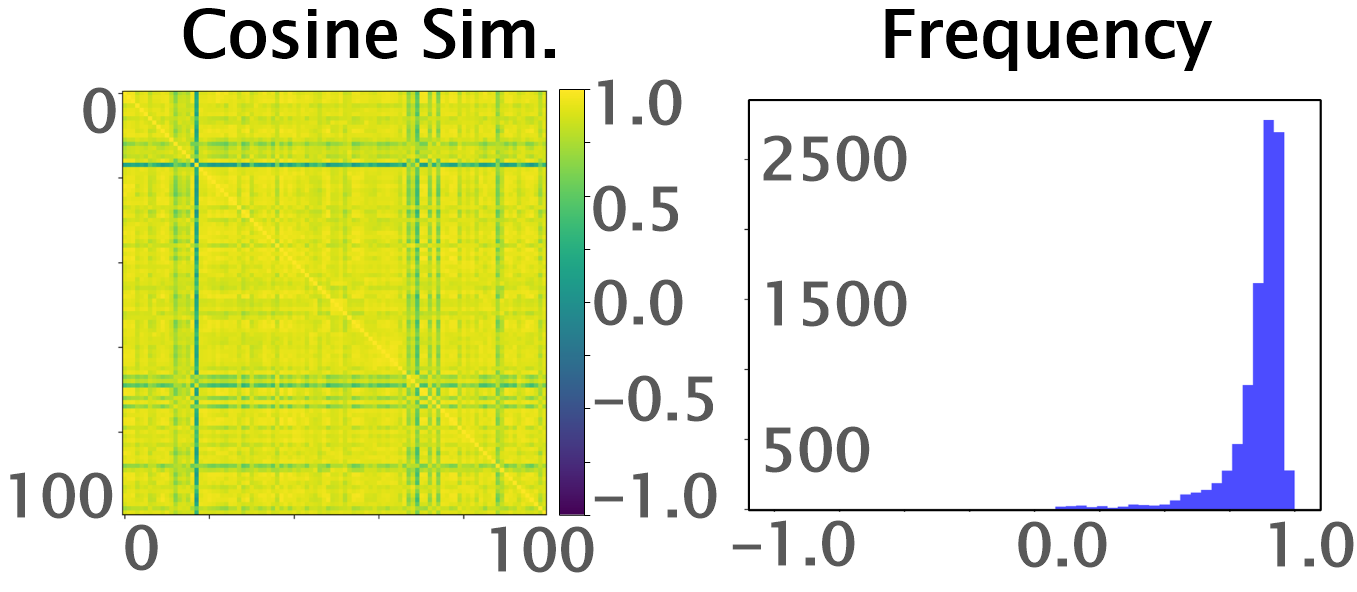}
    \caption{NC-Init only}
    \label{fig:aff_nc_init}
  \end{subfigure}\hfill
  \begin{subfigure}[t]{0.48\columnwidth}
    \centering
    \includegraphics[width=\linewidth]{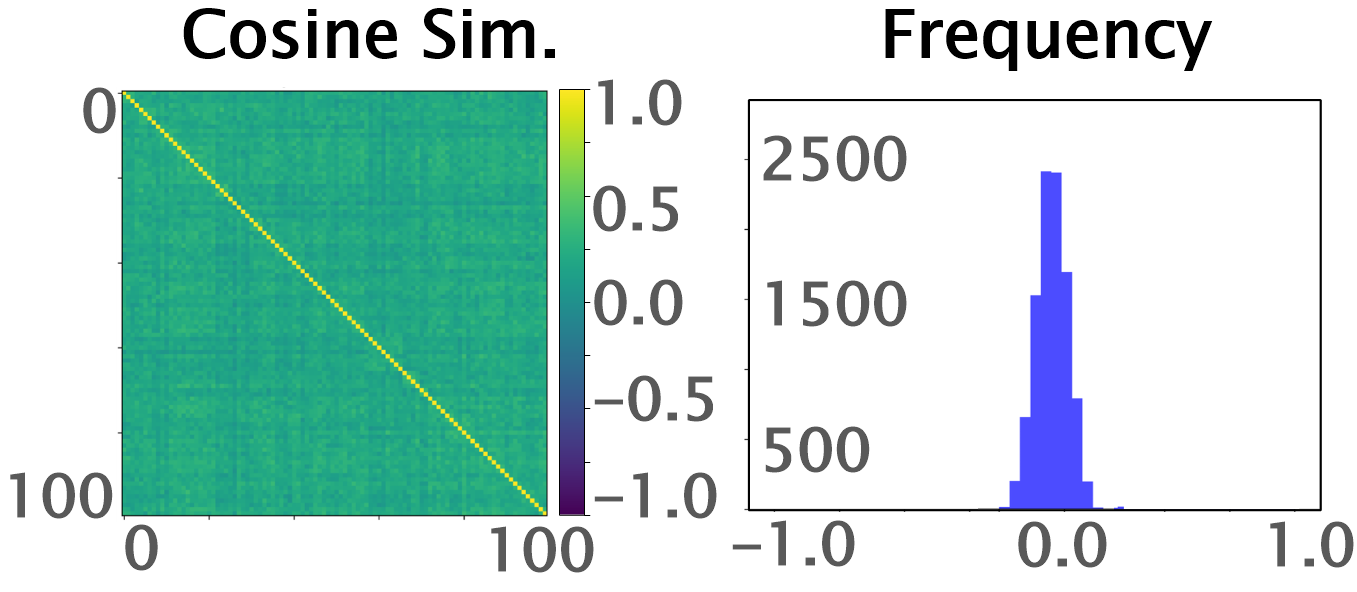}
    \caption{Random init + PA}
    \label{fig:aff_random}
  \end{subfigure}

  \begin{subfigure}[t]{0.48\columnwidth}
    \centering
    \includegraphics[width=\linewidth]{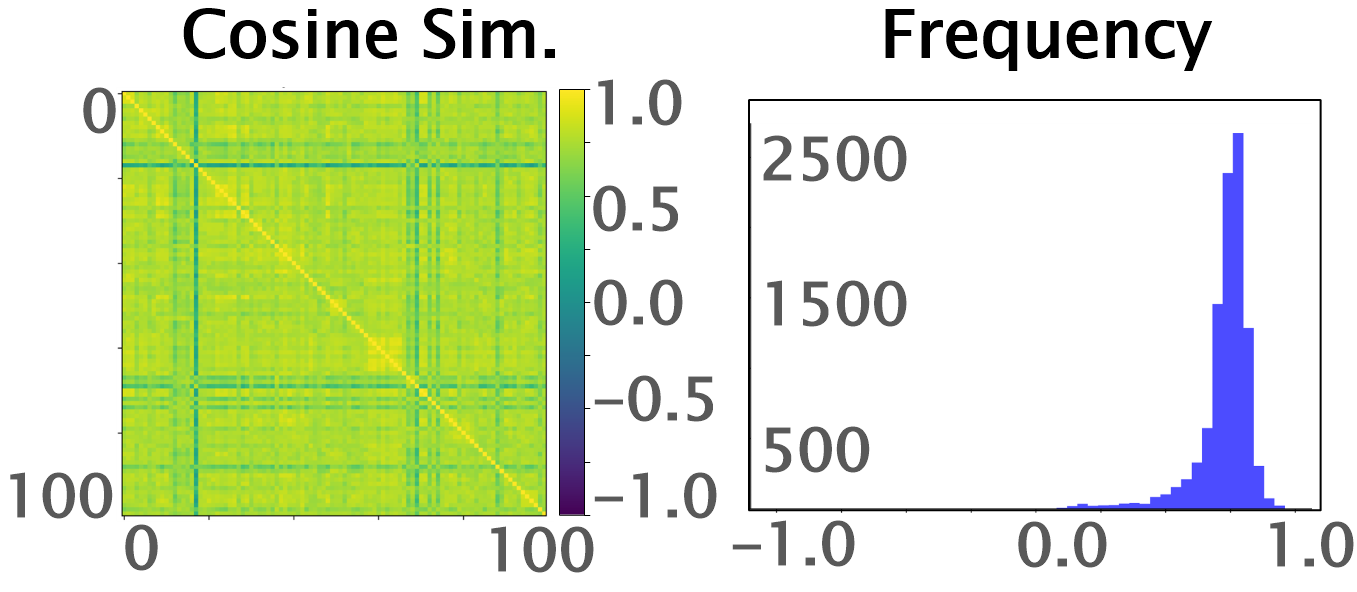}
    \caption{NC-Init + PA}
    \label{fig:aff_nc_pa}
  \end{subfigure}\hfill
  \begin{subfigure}[t]{0.48\columnwidth}
    \centering
    \includegraphics[width=\linewidth]{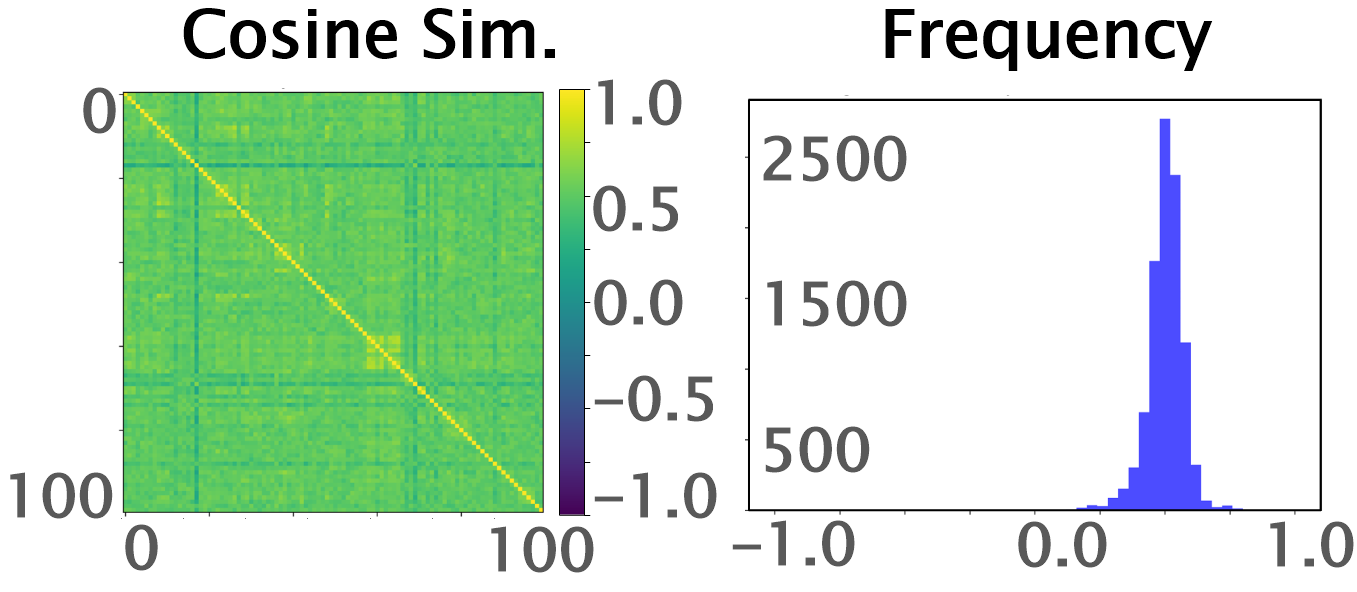}
    \caption{NC-Init + PI + PA}
    \label{fig:aff_nc_pi}
  \end{subfigure}
  \caption{\textbf{Proxy-to-proxy affinity matrices and off-diagonal cosine similarity histograms}.  
  (a) immediately after NC‐Init (R@1=62.20);  
  (b) after random‐Init + PA (R@1=81.75);  
  (c) after NC‐Init + PA (R@1=82.70);  
  (d) after NC‐Init + PI + PA (R@1=83.23).}
  \label{fig:affinity_histograms}
\end{figure}

Fig.\ref{fig:affinity_histograms} displays the proxy-to-proxy cosine similarity and corresponding off-diagonal similarity density across four distinct training procedures. In (a), we show the state immediately following NC-Init(prior to any metric-learning updates), where the cosine similarity appears almost entirely yellow, and the off-diagonal histogram peaks near 1. This reflects the strong NC structure present in the pretrained embeddings. Fig.\ref{fig:affinity_histograms}(b) illustrates the result of applying the Proxy-Anchor loss to a randomly initialized classifier, where inter-class similarities shrink toward zero, with off-diagonal similarities concentrated in the 0–0.3 range. In (c), NC-Init followed by Proxy-Anchor training reduces the initially high affinities seen in the pretrained state, while still preserving moderate inter-class alignment compared to random initialization. Finally, Fig.\ref{fig:affinity_histograms}(d) presents the full NC-Init + PI + Proxy-Anchor pipeline: perturbation injection further suppresses inter-proxy similarities, yielding affinity values lower than in (c) but higher than the near-zero levels of (b). This progression illustrates how our method effectively balances the retention of pretrained structure with the flexibility required for fine-grained adaptation.

\section{Conclusion}

In this paper, we introduce a simple yet principled method that first aligns classifier weights with the NC directions of a pretrained model, followed by the injection of small isotropic Gaussian noise. We theoretically demonstrate that this NC-Init + Perturbation scheme explicitly constrains cumulative weight drift from the pretrained solution via a novel drift bound, ensuring strictly smaller deviations compared to conventional fine-tuning. Empirically, we show that moderate, bounded drift consistently correlates with the highest Recall@K, confirming that our theoretical insights yield tangible retrieval improvements. To our knowledge, we are the first to propose that preserving Neural Collapse structure benefits fine‐tuning; further research is needed to elucidate the information encoded by pretrained models and to develop strategies for exploiting it in fine‐grained tasks.

\section{Acknowledgments}
We are deeply grateful to Inwon Lee for her invaluable support and encouragement. We are also grateful to Won-Seok Choi for insightful scholarly discussions.
This work was partly supported by the Institute of Information \& communications Technology Planning \& Evaluation (IITP) (
    RS-2024-00456709/34\%,
    RS-2021-II211341-Artificial Intelligence Graduate School Program(Chung-Ang University)/33\%,
    RS-2021-II211343-GSAI/10\%,
    RS-2022-II220953-PICA/5\%,
    RS-2021-II212068-AIHub/3\%,
    RS-2022-II220951-LBA/3\%
),
NRF (
    RS-2024-00353991-SPARC/3\%,
    RS-2023-00274280-HEI/3\%
),
KEIT (RS-2024-00423940/3\%), and 
Gwangju Metropolitan City (Artificial intelligence industrial convergence cluster development project/3\%) grant funded by the Korean government.

\bibliography{aaai2026}

\newpage
\appendix
\onecolumn

\begin{center}
    \noindent\huge{\textbf{Supplementary Material}}\\
    \bigskip
    \Large{Neural Collapse-Informed Initialization with \\ Perturbation Injection in Classification-based Metric Learning}
    \bigskip
\end{center}

 \setcounter{equation}{0}
 \renewcommand{\theequation}{A.\arabic{equation}}
 \setcounter{figure}{0}
 \renewcommand{\thefigure}{A.\arabic{figure}}
 \setcounter{table}{0}
 \renewcommand{\thetable}{A.\arabic{table}}
 \newcommand{\inlinemath}[1]{\fcolorbox{black}{white}{\ensuremath{#1}}}

{\Large
\begingroup\linespread{2.0}\selectfont 
\section{Overview of Contents}
\begin{enumerate}[label={}, leftmargin=*, itemsep=0.8em, parsep=0.5em, topsep=1em]
  \item \textbf{Proof of Theorem 1}
  
  \item \textbf{Additional Analysis on the Neural Collapse Phenomenon in the Pre‐Trained Model}
    \begin{itemize}[noitemsep, leftmargin=1.5em]
      \item Observation 1
      \item PCA Analysis Across Datasets
    \end{itemize}

  \item \textbf{Additional Experimental Results}
    \begin{itemize}[noitemsep, leftmargin=1.5em]
      \item Analysis of Proxy Drift and Recall on Remaining Datasets
      \item Experiments on ImageNet‐1K
        \begin{itemize}[noitemsep,leftmargin=2.5em]
          \item Ablation: Initialization vs.\ Perturbation
          \item Comparison with Other Regularization Methods
        \end{itemize}
      \item Analysis on Fast Convergence
      \item Performance Evaluation Under Severe Class Imbalance
    \end{itemize}

  \item \textbf{Limitation}
\end{enumerate}
\endgroup
}

\newpage

\section{Proof of Theorem 1}\label{sec:th1}

We define the notations as follows:
\begin{itemize}
  \item $C$: number of classes  
  \item $x\in\mathbb R^d$: embedding vector of an input  
  \item $w_c\in\mathbb R^d$: pre‐softmax weight for class $c$  
  \item $\tilde x = x/\|x\|,\;\tilde w_c = w_c/\|w_c\|$: unit‐normalized embedding and proxy  
  \item $T>0$: temperature (scaling) hyperparameter  
  \item $v_c\in\mathbb R^d$: NC-Init direction for class $c$ (first un-centered PC)  
  \item $w_c^0 = v_c$: NC-Init initialization  
  \item $w_c^* = \arg\min_w L_{\rm NS}(w)$: convergence of pure‐gradient training  
  \item $w_c^T$: after $T$ steps of NC-Init + PI, with $\varepsilon_t\sim\mathcal N(0,\sigma^2 I)$  
  \item $\eta$: learning rate  
  \item $\sigma^2$: noise variance for PI  
  \item $\mu>0$: PL constant  
  \item $G^2 = \sup_t\|\nabla L_{\rm NS}(w_t)\|^2$: gradient‐norm bound  
\end{itemize}

\begin{definition}
The drifts are defined as: 
\[
D_{\rm init} = \|w^0_c - v_c\|^2,\quad
D_{\rm grad} = \|w^*_c - v_c\|^2,\quad
D_{\rm PI}(T) = \mathbb{E}  \left[ \|w^T_c-v_c\|^2 \right]. 
\]
\end{definition}

Norm-Softmax Loss is defined as:
\begin{equation}
\label{eq_ns}
L_{\rm NS}(w; x,y)
\;=\;
-\log
\frac{\exp\!\bigl((\tilde x^\top\tilde w_y)/T\bigr)}
{\sum_{c=1}^C\exp\!\bigl((\tilde x^\top\tilde w_c)/T\bigr)},
\quad \text{s.t.} \tilde x := \frac{x}{\lVert x \rVert }, \tilde w_c := \frac{w_c}{\lVert w_c \rVert}.
\end{equation}

\begin{proposition} [Gradient Bound]
\label{prop_gb}
\[
\|\nabla_w L_{\rm NS}(w;x,y)\|\;\le\;\frac{\sqrt C}{T}.
\]
\end{proposition}

\begin{proof}%
\[
\frac{\partial L}{\partial w_c}
=-\frac1T(\mathbb I[c=y]-p_c)\,\tilde x,
\quad
\|\partial L/\partial w_c\|\le1/T.
\]
Thus, 
\(
\|\nabla_wL\|
=\sqrt{\sum_{c=1}^C(1/T)^2}
=\sqrt C/T.
\)
\end{proof}

\begin{lemma}[One-step Drift Bound]

Let us fix a class $c$, so that we can define $w := w_c, v:=v_c$.

Let
\[
w_{t+1}
= w_t - \eta\,g_t,
\quad
g_t = \nabla L_{\rm NS}(w_t+\varepsilon_t),
\quad
\varepsilon_t\sim\mathcal N(0,\sigma^2I).
\]
We can define the \emph{gradient error}, as follows:
\[
\delta_t = g_t - \nabla L_{\rm NS}(w_t),
\quad
\|\delta_t\|\le L\,\|\varepsilon_t\|,
\quad
\mathbb E[\|\delta_t\|^2]\le L^2\,\mathbb E[\|\varepsilon_t\|^2]
= L^2\,d\,\sigma^2.
\]
Then,
\[
\mathbb E\bigl[\|w_{t+1}-v\|^2\mid w_t\bigr]
\;\le\;
(1-\eta\mu)\,\|w_t-v\|^2
\;+\;
\eta^2G^2
\;+(\eta^2+\frac{4}{\mu}){L^2\,d\,\sigma^2}.
\]
\end{lemma}

\begin{proof}

We begin by expanding the squared norm:
$$
\mathbb{E}[\|w_{t+1}-v\|^2\mid w_t\bigr]=\mathbb{E}[\|\,w_t - v - \eta\nabla L(w_t) - \eta\delta_t\|^2]
$$
Expanding the square gives:
$$=\|w_t - v -\eta\nabla L(w_t)\|^2
  + \eta^2\,\mathbb{E}[\|\delta_t\|^2]
  +2\,\mathbb{E}\bigl[(w_t-v-\eta\nabla L(w_t))^\top(-\eta\delta_t)\bigr].$$

We now consider each term separately.
First term:
$$\|w_t - v - \eta\nabla L(w_t)\|^2 = \|w_t - v\|^2 - 2\eta\,\langle w_t - v,\nabla L(w_t)\rangle + \eta^2\,\|\nabla L(w_t)\|^2.$$

From Assumption 3.3 in~\citet{karimi2016linear} (specifically (A2)), we have:
$(w_t-v)^\top\nabla L(w_t)\ge\mu\|w_t-v\|^2$ for some $\mu>0$.
Thus,
$$
-2\eta(w_t-v)^\top\nabla L(w_t)\le-2\eta\mu\|w_t-v\|^2.
$$
Substituting this back:
$$
\begin{aligned} \|w_t - v - \eta\nabla L(w_t)\|^2 &\le \|w_t-v\|^2 -2\eta\mu\,\|w_t-v\|^2 +\eta^2\|\nabla L(w_t)\|^2\\ &= (1 - 2\eta\mu)\,\|w_t-v\|^2 \;+\; \eta^2\,\|\nabla L(w_t)\|^2. \end{aligned}
$$

Second term (cross term):
$$
{2\,\mathbb{E}\left[(w_t - v - \eta \nabla L(w_t))^\top (-\eta \delta_t)\right]} = -2\eta\,\mathbb{E}\langle A, \delta_t \rangle,
$$
where
$$A := w_t - v - \eta\,\nabla L(w_t).$$
Taking absolute value:
$$\left|{2\,\mathbb{E}\left[(w_t - v_c - \eta \nabla L(w_t))^\top (-\eta \delta_t)\right]}\right| \;\le\; 2\eta\,\mathbb{E}[|\langle A,\delta_t\rangle|].$$

By the Cauchy–Schwarz inequality:
$$2\eta\,|\langle A,\delta_t\rangle| \;\le\; 2\eta\,\|A\|\,\|\delta_t\|.$$

Applying Young’s inequality:
$$\|A\|\,\|\delta_t\| \;\le\; \frac{\eta\mu}{2}\,\|A\|^2 \;+\; \frac{\|\delta_t\|^2}{(\eta\mu/2)} = \frac{\eta\mu}{2}\,\|A\|^2 \;+\; \frac{2}{\eta\mu}\,\|\delta_t\|^2.$$

which leads to:
$$2\eta\,\mathbb{E}[|\langle A,\delta_t\rangle| \le\; \eta^2\mu\,\|A\|^2 \;+\; \frac{4}{\mu}\,\mathbb{E}[|\delta_t\|^2].$$

Now, for the term $\|A\|^2$, we have:
$$
\|A\|^2 = \|(w_t-v)-\eta\nabla L(w_t)\|^2 \;\le\; 2\,\|w_t-v\|^2 + 2\eta^2\,\|\nabla L(w_t)\|^2,$$
so,
$$
\eta^2\mu\,\|A\|^2 \le\; 2\eta^2\mu\|w_t-v\|^2 + 2\eta^4\mu\,\|\nabla L(w_t)\|^2.
$$

Putting everything together:
$$\mathbb{E}[\|w_{t+1}-v\|^2\mid w_t\bigr]=\|w_t - v -\eta\nabla L(w_t)\|^2
  + \eta^2\,\mathbb{E}[\|\delta_t\|^2]
  +2\,\mathbb{E}\bigl[(w_t-v-\eta\nabla L(w_t))^\top(-\eta\delta_t)\bigr].$$
$$
\le (1 - 2\eta\mu)\,\|w_t-v\|^2 \;+\; \eta^2\,\|\nabla L(w_t)\|^2 + 2\eta^2\mu\|w_t-v\|^2 + 2\eta^4\mu\,\|\nabla L(w_t)\|^2 + \frac{4}{\mu}\,\mathbb{E}[||\delta_t\|^2] + \eta^2 \mathbb{E}[||\delta_t\|^2].
$$
$$
= (1-2\eta\mu+2\eta^2\mu)||w_t-v||^2+(\eta^2+2\eta^4\mu)||\nabla L(w_t)||^2+\left(\eta^2+\frac{4}{\mu}\right)\mathbb{E}[||\delta_t||^2]
$$

Assuming the learning rate satisfies $0 \le \eta \le 0.1$, we can simplify:

$$\mathbb{E}[\|w_{t+1}-v\|^2\mid w_t\bigr] \le (1-\eta\mu)||w_t-v||^2+(\eta^2+2\eta^4\mu)||\nabla L(w_t)||^2+\left(\eta^2+\frac{4}{\mu}\right)\mathbb{E}[||\delta_t||^2]$$
$$ \approx (1-\eta\mu)||w_t-v||^2+\eta^2||\nabla L(w_t)||^2+\left(\eta^2+\frac{4}{\mu}\right)\mathbb{E}[||\delta_t||^2] $$
$$
\le (1-\eta\mu)||w_t-v||^2+\eta^2G^2+\left(\eta^2+\frac{4}{\mu}\right)L^2d\sigma^2.
$$
\end{proof}

\begin{theorem}[Upper Bound of Drift after T-step]
Under assumption 3.3, for any $T\ge1$,
\[
D_{\rm PI}(T)
\;\le\;
(1-\eta\mu)^T\,D_{\rm init}
\;+\;
\underbrace{\frac{\eta^2G^2 + (\eta^2 + \frac{4}{\mu}) L^2d\,\sigma^2}{\eta\mu}}_{=:R^2}
\;\bigl(1 - (1-\eta\mu)^T\bigr).
\]
In particular,
\(\displaystyle\limsup_{T\to\infty}D_{\rm PI}(T)\le R^2.\)
\end{theorem}

\begin{proof}
Let $a_t=\mathbb{E}[\|w_t-v\|^2]$.  From Lemma 1:
\[
a_{t+1}\le(1-\eta\mu)a_t + C,
\quad
C=\eta^2G^2 + (\eta^2+\frac{4}{\mu}){L^2d\,\sigma^2}.
\]
By unrolling for $t=0,\dots,T-1$ and summing the geometric series:
\[
a_T\le(1-\eta\mu)^T a_0
+ C\sum_{i=0}^{T-1}(1-\eta\mu)^i
=(1-\eta\mu)^T D_{\rm init}
+\frac{C}{\eta\mu}\Bigl(1-(1-\eta\mu)^T\Bigr).
\]
Taking $T\to\infty$ yields the stated $\limsup$ bound.
\end{proof}

\begin{lemma}[Lower Bound on $D_{\rm grad}$ via Smoothness]
By $L$-smoothness,
\[
F(v)-F(w^*) \;\le\;\tfrac L2\|v-w^*\|^2
=\tfrac L2\,D_{\rm grad},
\]
and hence
\[
\frac{2}{L}\bigl(F(v)-F(w^*)\bigr)\;\le\;D_{\rm grad}.
\]
\end{lemma}
\begin{proof}
From the definition of $L$-smoothness we have for all $u,v$:
\[
F(u)\le F(v)+\langle\nabla F(v),u-v\rangle+\tfrac L2\|u-v\|^2.
\]
Taking $u=v$ and $v=w^*$ (so $\nabla F(w^*)=0$) yields
\[
F(v)-F(w^*)\le\tfrac L2\|v-w^*\|^2=\tfrac L2\,D_{\rm grad},
\]
which immediately gives the claimed bound.
\end{proof}

\bigskip
\begin{lemma}[Existence of $(\eta,\sigma)$]
Set
\[
\epsilon=\frac{2}{L}\bigl(F(v)-F(w^*)\bigr)>0.
\]
Then there exists a pair $(\eta,\sigma)$ such that
\[
R^2(\eta,\sigma)
=\frac{\eta^2G^2 + (\eta^2 + \frac{4}{\mu})L^2d\,\sigma^2}{\eta\mu}
<\epsilon.
\]
In particular, one may first choose $\eta_0>0$ with 
\(\tfrac{\eta_0 G^2}{\mu}<\tfrac\epsilon2\), and then pick 
\[
0\le\sigma<\sqrt{\frac{\mu^2\epsilon}{2\,(\eta_0^2+\tfrac4\mu)\,L^2d}}
\]
so that the noise term also stays below $\epsilon/2$.  Hence
$R^2(\eta_0,\sigma)<\epsilon\le D_{\rm grad}$.
\end{lemma}
\begin{proof}
First observe 
\(
R^2(\eta,0)=\tfrac{\eta G^2}{\mu}\to0
\) 
as $\eta\to0^+$, so we can pick $\eta_0$ small enough that 
\(\tfrac{\eta_0G^2}{\mu}<\tfrac\epsilon2\).  
Then with $\eta=\eta_0$, the remaining term in 
\(R^2=\tfrac{\eta_0^2G^2}{\mu}+\tfrac{(\eta_0^2+4/\mu)L^2d\,\sigma^2}{\mu}\)
can be made $<\tfrac\epsilon2$ by choosing 
\(\sigma^2<\tfrac{\mu^2\epsilon}{2\,(\eta_0^2+4/\mu)\,L^2d}\).  
Thus $R^2(\eta_0,\sigma)<\epsilon$, as required.
\end{proof}

\begin{corollary}[Corollary of, Drift Reduction vs.\ Pure Gradient]
If
\[
R^2
< 
D_{\rm grad},
\]
then
\(\displaystyle \limsup_{T\to\infty}D_{\rm PI}(T)\le R^2 < D_{\rm grad}.\)
Hence NC-Init+PI maintains a strictly smaller drift from $v$ than pure‐gradient training.
\end{corollary}

\noindent\emph{This completes the proof that NC-Init+PI can always be configured to yield}
\(\displaystyle D_{\rm PI}(T)<D_{\rm grad}\). 

Finally, we highlight an important practical implication of our analysis. NC-Init tightly aligns proxies with their pretrained directions—thereby fully leveraging rich, pretrained feature structure—but at the cost of narrowing inter-class decision boundaries, which can hinder fine-grained metric learning. Perturbation Injection counteracts this by stochastically widening those regions. Crucially, our drift‐bound results guarantee that one can calibrate the noise magnitude $\sigma$ and learning rate $\eta$ to expand decision boundaries sufficiently for improved class separation, yet prevent perturbations from erasing the underlying pretrained geometry. Thus, NC-Init delivers backbone knowledge, PI provides controlled exploration, and the pair $(\sigma, \eta)$ serves as tunable knobs to strike the optimal balance.

\section{Additional Analysis of the Neural Collapse Phenomenon in the Pre-trained Model}
\label{sec:pretrained-nc-analysis}
\subsection{Observation 1}\label{sec:obs1}

\begin{figure}[t]
  \centering
  \begin{subfigure}[b]{0.48\linewidth}
    \centering
    \includegraphics[width=\linewidth]{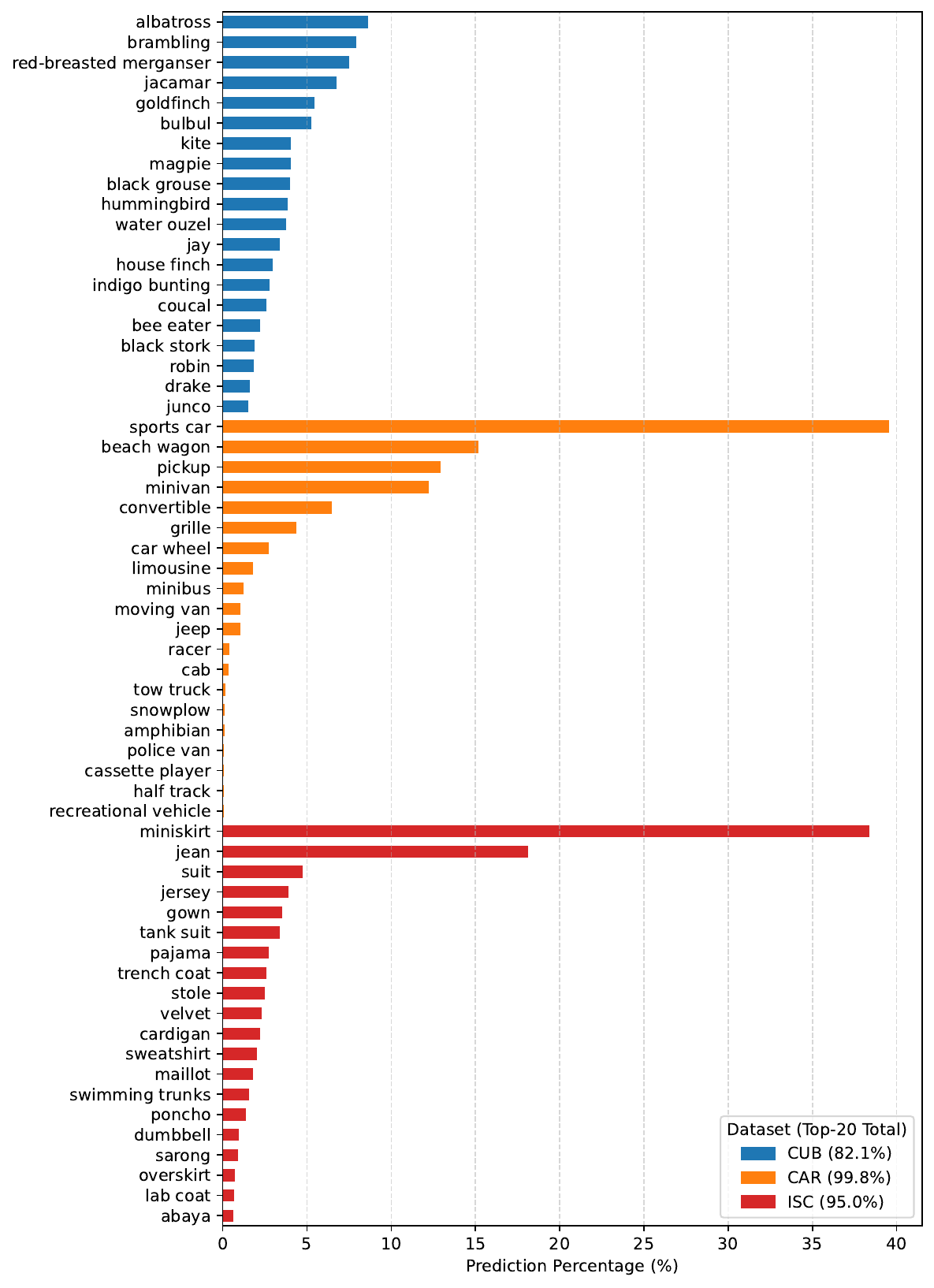}
    \caption{Top 20 classes for CUB, CAR, ISC }
    \label{fig:dist-cub-car-isc}
  \end{subfigure}
  \hfill
  \begin{subfigure}[b]{0.48\linewidth}
    \centering
    \includegraphics[width=\linewidth]{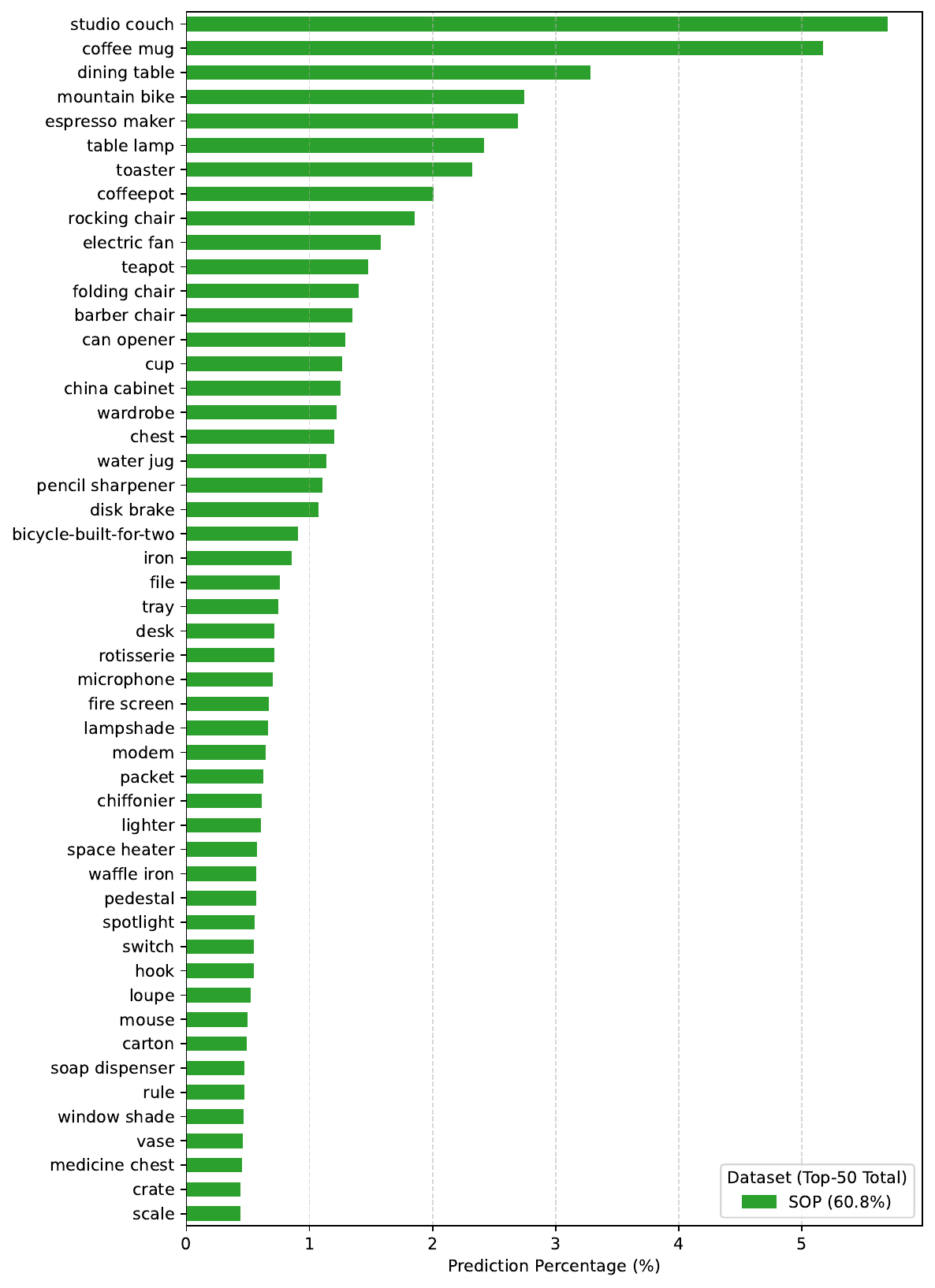}
    \caption{Top 50 classes for SOP }
    \label{fig:dist-sop}
  \end{subfigure}
  \caption{Predicted ImageNet class distributions for fine-grained benchmarks.}
  \label{fig:imagenet-distribution}
\end{figure}

Fig.~\ref{fig:imagenet-distribution} provides a detailed view of how fine-grained benchmark images are classified by the pretrained ImageNet backbone. For each dataset, we aggregate the predicted ImageNet class counts over all images, sort classes by descending frequency, and truncate to the top 20 classes for CUB, CAR, and ISC, and to the top 50 classes for SOP. The y-axis lists the selected ImageNet class indices, and the x-axis shows the corresponding fraction of images predicted as that class. The numbers in the legend—for example, CUB: 82.1\% or CAR: 99.8\%—denote the fraction of predictions that fall within those top 20 (or 50) ImageNet classes. From these plots, one can clearly see that the CAR and ISC dataset’s predictions are highly concentrated in a very small subset of classes, confirming a stronger collapse and alignment in the pretrained feature space for that dataset.

\subsection{PCA Analysis Across Datasets}\label{sec:pca_add}

We extend our PCA‐based analysis to the CUB, SOP, and ISC datasets using the same experimental setup in Fig.\ref{fig:PC1}. For each dataset, we select another target class (No.23) in the main text to show that the observed phenomena are not specific to a single class. We identify near and far classes via the cosine similarity of their uncentered first principal components and project features into the principal component space of the far classes. As shown in Appendix  Fig.~\ref{fig:PC_all}, the randomly initialized models ($f_0$) yield diffuse, scattered distributions, whereas the pretrained models ($f_1$) exhibit pronounced collapse of both intra‐ and inter‐class variance. These consistent trends confirm that the NC-induced alignment and collapse phenomena are consistently observed across diverse fine-grained datasets.

\section{Additional Experimental Results}\label{sec:add_exps}

\subsection{Analysis of Proxy Drift and Recall on Remaining Datasets}\label{sec:drift_remain}

Table \ref{table:eta_sigma_sop_isc} presents the proxy drift and Recall@1 for each warmup LR \(\eta\), evaluated under three configurations: the random‐initialization baseline (no PI), NC-Init only (\(\sigma=0\)), and NC-Init + PI with \(\sigma=10^{-4}\) on SOP and \(\sigma=10^{-3}\) on ISC. Unlike Fig.3 in the main text, applying NC-Init does not cause a dramatic drop in proxy drift from 2.0, but instead keeps it below 2 in all settings—which is still lower than the baseline. Adding PI on top of NC-Init yields drift values almost identical to those of NC-Init alone, while overall Recall@1 improves across all $\eta$ settings. These results are consistent with the claim in the main text that PI provides a modest yet consistent boost in retrieval performance without significantly disrupting the NC alignment preserved by NC-Init.

\begin{table}[h]
\centering
\caption{\textbf{Comparison of three configurations of our method}—baseline, NC-Init only, and NC-Init with PI—across different warm-up LR \(\eta\) on the SOP and ISC datasets.}
\label{table:eta_sigma_sop_isc}
\footnotesize
\resizebox{\columnwidth}{!}{
\begin{tabular}{c
                |cc|cc|cc  %
                ||cc|cc|cc} %
\toprule
\multirow{2}{*}{$\eta$}
  & \multicolumn{6}{c||}{\bfseries SOP}
  & \multicolumn{6}{c}{\bfseries ISC} \\
  & \multicolumn{2}{c|}{Baseline}
  & \multicolumn{2}{c|}{NC-Init only}
  & \multicolumn{2}{c||}{NC-Init+PI}
  & \multicolumn{2}{c|}{Baseline}
  & \multicolumn{2}{c|}{NC-Init only}
  & \multicolumn{2}{c}{NC-Init+PI} \\
  & Drift & R@1 & Drift & R@1 & Drift & R@1
  & Drift & R@1 & Drift & R@1 & Drift & R@1 \\
\midrule
\(5\times10^{-4}\) 
  & 2.0215 & 81.47 & 1.8283 & 81.56 & 1.8408 & 81.60
  & 2.0200 & 91.29 & 1.7670 & 91.52 & 1.7674 & 91.66 \\
\(1\times10^{-3}\)
  & 2.0276 & 81.53 & 1.8498 & 81.62 & 1.8995 & 81.73
  & 2.0255 & 91.68 & 1.7862 & 91.90 & 1.7870 & 91.91 \\
\(5\times10^{-3}\)
  & 2.0298 & 81.79 & 1.9136 & 81.87 & 1.9128 & 82.48
  & 2.0245 & 91.96 & 1.8587 & 92.14 & 1.8588 & 92.46 \\
\bottomrule
\end{tabular}
}
\end{table}

\begin{figure}[H]
  \centering
  \begin{subfigure}[t]{0.24\linewidth}
    \centering
    \includegraphics[width=\linewidth]{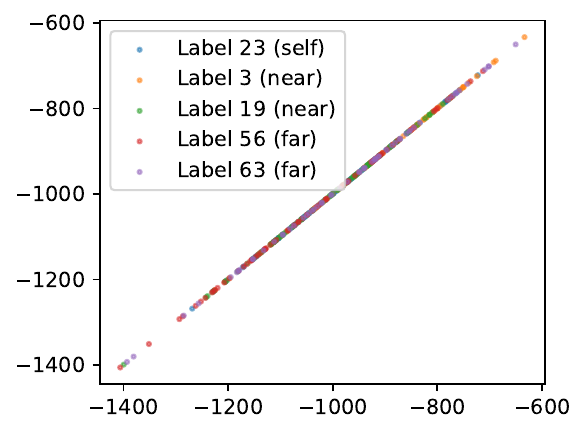}
    \caption{$f_0$ (CAR)}
    \label{fig:PC_all_f0_car}
  \end{subfigure}
  \begin{subfigure}[t]{0.24\linewidth}
    \centering
    \includegraphics[width=\linewidth]{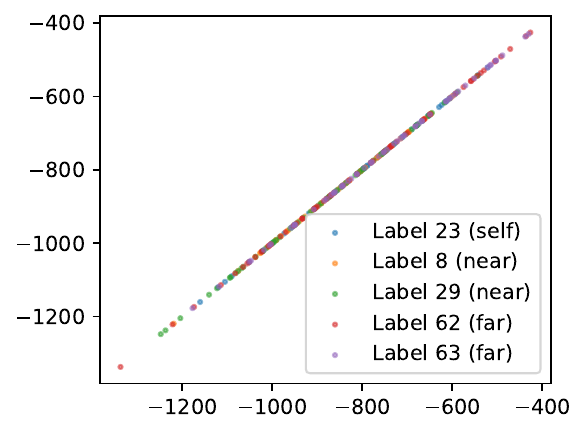}
    \caption{$f_0$ (CUB)}
    \label{fig:PC_all_f0_cub}
  \end{subfigure}
  \begin{subfigure}[t]{0.24\linewidth}
    \centering
    \includegraphics[width=\linewidth]{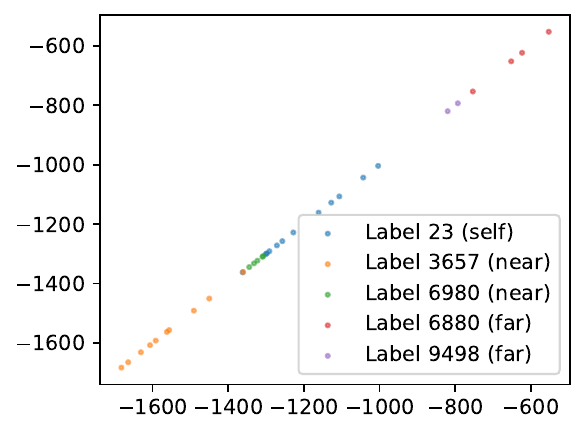}
    \caption{$f_0$ (SOP)}
    \label{fig:PC_all_f0_sop}
  \end{subfigure}
  \begin{subfigure}[t]{0.24\linewidth}
    \centering
    \includegraphics[width=\linewidth]{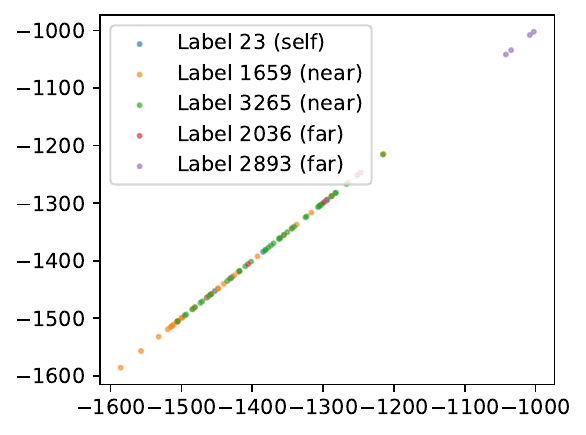}
    \caption{$f_0$ (ISC)}
    \label{fig:PC_all_f0_isc}
  \end{subfigure}

  \vspace{2mm}

  \begin{subfigure}[t]{0.24\linewidth}
    \centering
    \includegraphics[width=\linewidth]{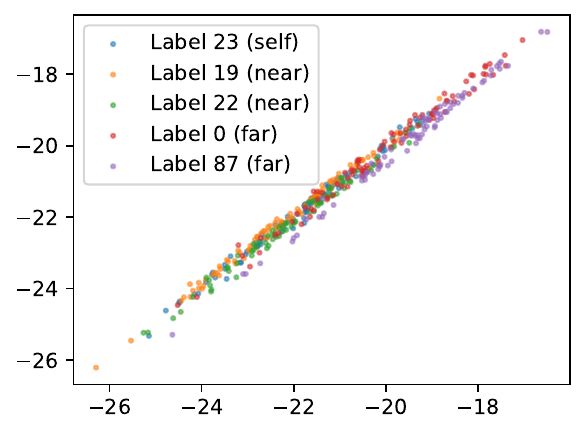}
    \caption{$f_1$ (CAR)}
    \label{fig:PC_all_f1_car}
  \end{subfigure}
  \begin{subfigure}[t]{0.24\linewidth}
    \centering
    \includegraphics[width=\linewidth]{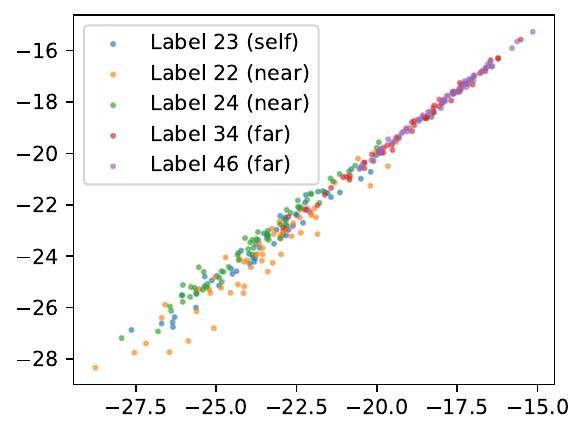}
    \caption{$f_1$ (CUB)}
    \label{fig:PC_all_f1_cub}
  \end{subfigure}
  \begin{subfigure}[t]{0.24\linewidth}
    \centering
    \includegraphics[width=\linewidth]{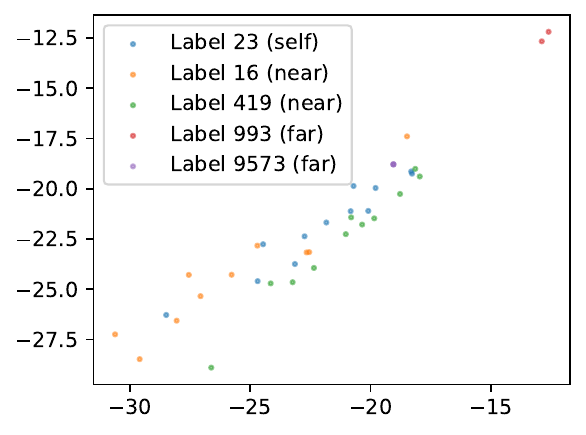}
    \caption{$f_1$ (SOP)}
    \label{fig:PC_all_f1_sop}
  \end{subfigure}
  \begin{subfigure}[t]{0.24\linewidth}
    \centering
    \includegraphics[width=\linewidth]{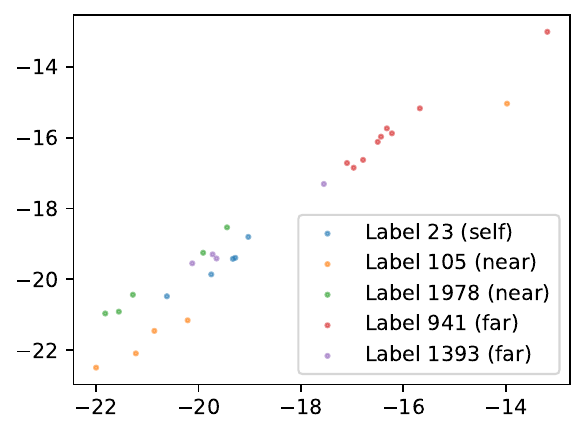}
    \caption{$f_1$ (ISC)}
    \label{fig:PC_all_f1_isc}
  \end{subfigure}

  \vspace{-2mm}
  \caption{PCA projections into the far‐class principal component space for four datasets. Top row: random initialization ($f_0$). Bottom row: ImageNet‐pretrained model ($f_1$). All datasets exhibit the same NC‐induced alignment and collapse phenomena observed in Fig.~\ref{fig:PC1} in the main text.}
  \label{fig:PC_all}
  \vspace{-4mm}
\end{figure}
\subsection{Experiments on Imagenet-1k}\label{sec:1k}

In addition to the ImageNet-21k results presented in the main text, we also evaluated our approach on a ResNet-50 backbone pretrained on ImageNet-1k to demonstrate its broad applicability. In our experiments, we selected NS as the baseline because it directly use the original class labels without additional operations. As shown in Tables \ref{tab:cub_results} and \ref{table:LS_comparison}, our method yields consistent gains over the baseline on ImageNet-1k. Using ImageNet-1k, we first performed a detailed ablation study to quantify the contribution of each individual module. Next, we conducted an entropy-based analysis of our training dynamics. Finally, we compared our approach against several popular regularization techniques—such as label smoothing and advanced mixup variants, highlight its superiority in preserving pretrained feature geometry while still achieving strong task-specific adaptation.

\subsubsection{Ablation: Initialization vs.\ Perturbation}\label{sec:ablate_init_pi}
We compared five variants on CUB—(i) the pretrained backbone alone, (ii) NormSoftmax (NS), (iii) NS with NC-Init, (iv) NS with PI, and (v) NS + NC + PI—reporting  Recalls. All runs share the same learning rate \(\eta\) and train for \(T\) steps; This allows us directly compare the effects of initialization and perturbation on both alignment with pretrained directions and downstream retrieval performance.

\begin{table*}[h]
    \centering
    \caption{Recall@k performance for \textbf{five variants of our proposed method}. Note that in the NS+PI cases, standard Kaiming initialization is used. These results represent the mean $\pm$ standard deviation computed over three independent runs for each configuration.}
    \label{tab:cub_results}
    \begin{tabular}{lcccc}
        \toprule
        CUB dataset & R@1 & R@2 & R@4 & R@8\\
        \midrule
        pretrained model & 54.0 $\pm$ 0.05 & 67.0 $\pm$ 0.12 & 78.4 $\pm$ 0.05 & 87.0 $\pm$ 0.00 \\
         +  NS & 66.7 $\pm$0.17 &	77.1 $\pm$0.12 &	85.4 $\pm$0.26 &	91.2 $\pm$0.05 \\
         \midrule
         +  NS + NC\_init & 67.2$\pm$0.05 & 77.4$\pm$0.08 & 86.2$\pm$0.09 & 91.5$\pm$0.08 \\
         \midrule
        + NS + PI & 66.9$\pm$0.08 & 77.7$\pm$0.12 & 86.0$\pm$0.05 & 91.2$\pm$ 0.05 \\

        \midrule
         + NS + NC\_init + PI &67.5$\pm$0.08 & 78.0$\pm$0.12 & 86.3$\pm$0.08 & 91.8$\pm$0.05  \\
        \bottomrule
    \end{tabular}
\end{table*}

Table \ref{tab:cub_results} reports the recall performance on the CUB dataset using a ResNet50 pretrained on ImageNet-1k as the backbone with Norm Softmax (NS) finetuning. For the baseline NS, adding only NC-init results in a 0.5\% improvement in Recall@1. In contrast, when only Perturbation Injection (PI) is applied (with standard Kaiming initialization), we observe a 0.2\% improvement which are not as significant. However, when both NC-init and PI are combined, it yields a 0.8\% improvement in Recall@1. These results indicate that the two modules need to work in tandem to produce meaningful performance gains.

\subsubsection{Comparison with Other Regularization Methods}\label{sec:other_reg}

We compared our method with both classical and recent regularization techniques in DML. Specifically, we evaluated its effectiveness against Label Smoothing when applied to NormSoftmax, as well as against more advanced regularization strategies such as Proxy Synthesis~\citet{gu2021proxy} and Metrix~\citet{venkataramanan2021takes}.

\begin{figure}[t]
  \centering
  \begin{subfigure}[t]{0.39\textwidth}
    \vspace{0pt}
    \includegraphics[width=\linewidth]{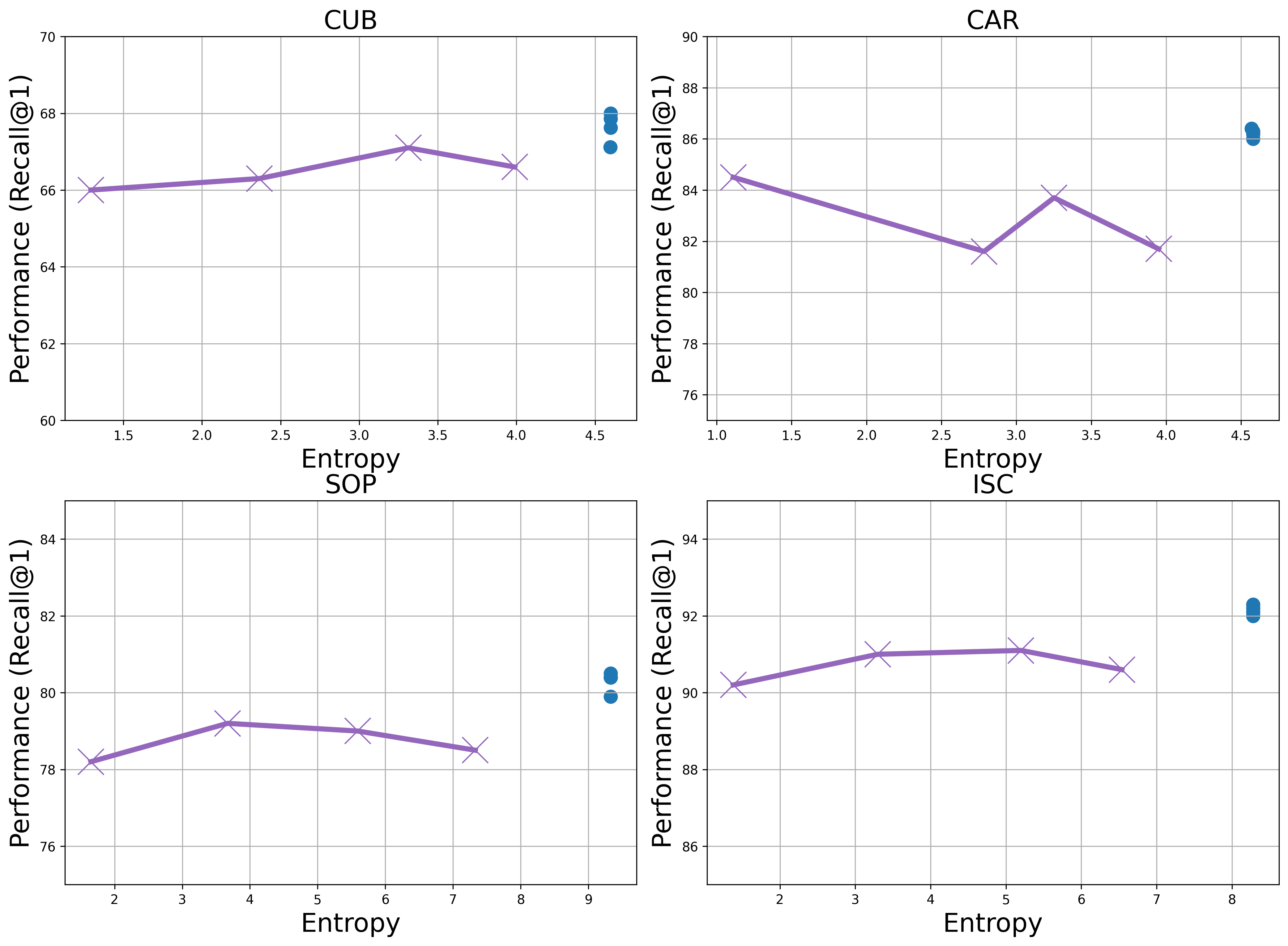}
    \caption{%
      \textbf{Comparison of Recall@1 performance and entropy for NS+Ours and NS+LS}
      across four datasets: CUB, CAR, SOP, and ISC.}
    \label{fig:entropy}
  \end{subfigure}\hfill%
  \begin{subfigure}[t]{0.58\textwidth}
    \vspace{0pt}
    \centering
    \begin{tabular}{cc}
      \includegraphics[width=0.48\linewidth]{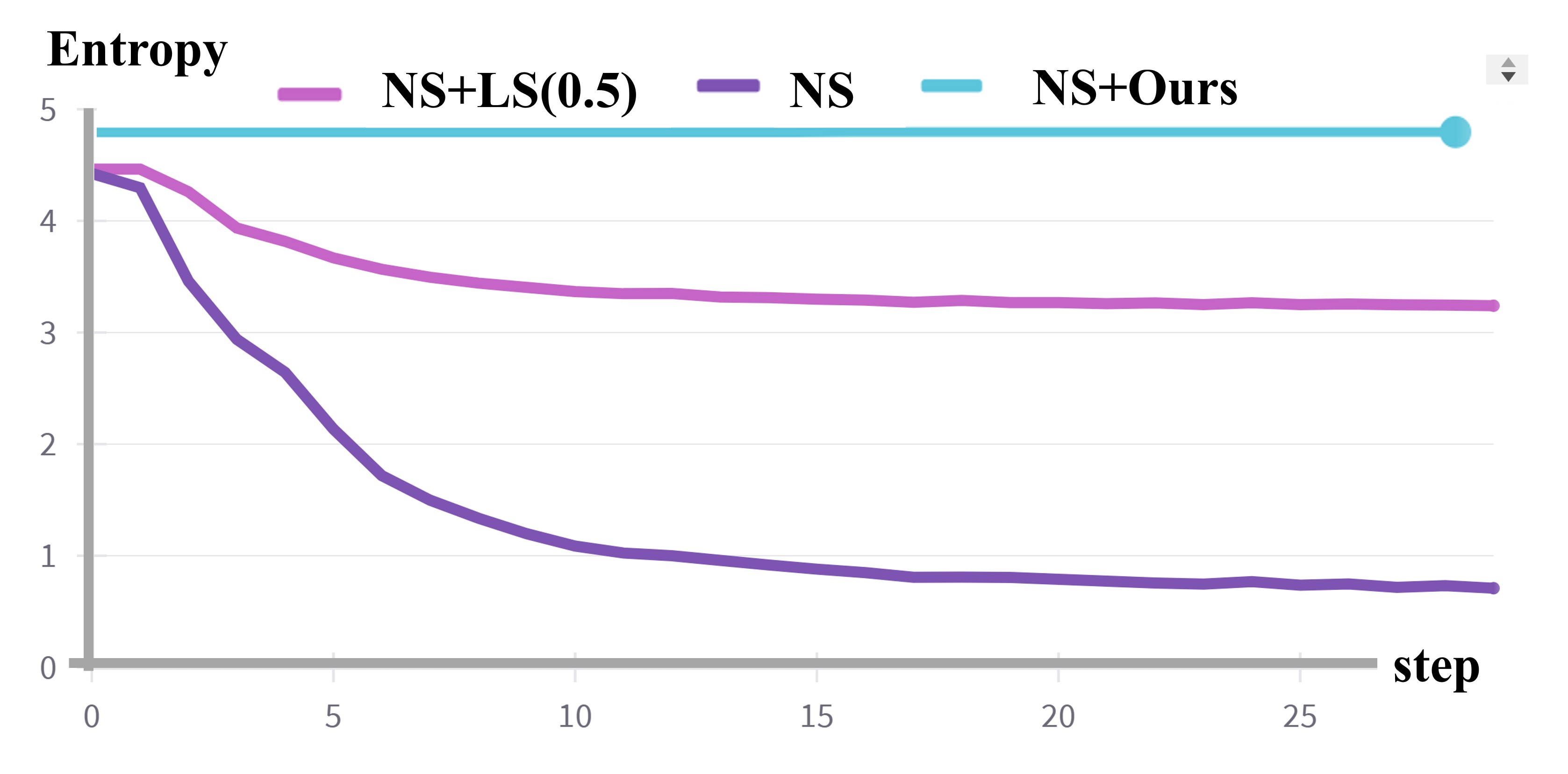}&
      \includegraphics[width=0.48\linewidth]{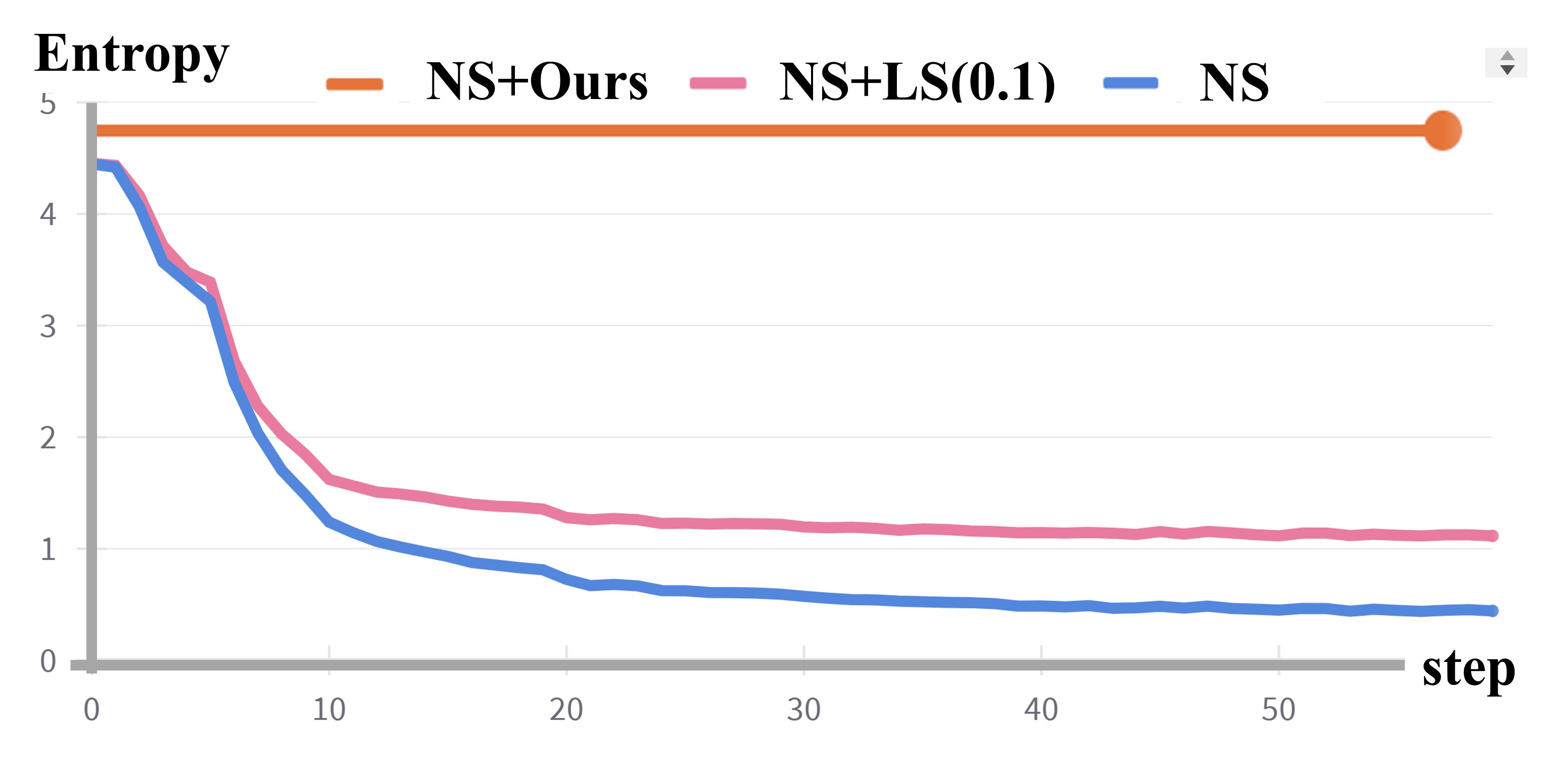}\\
      \includegraphics[width=0.48\linewidth]{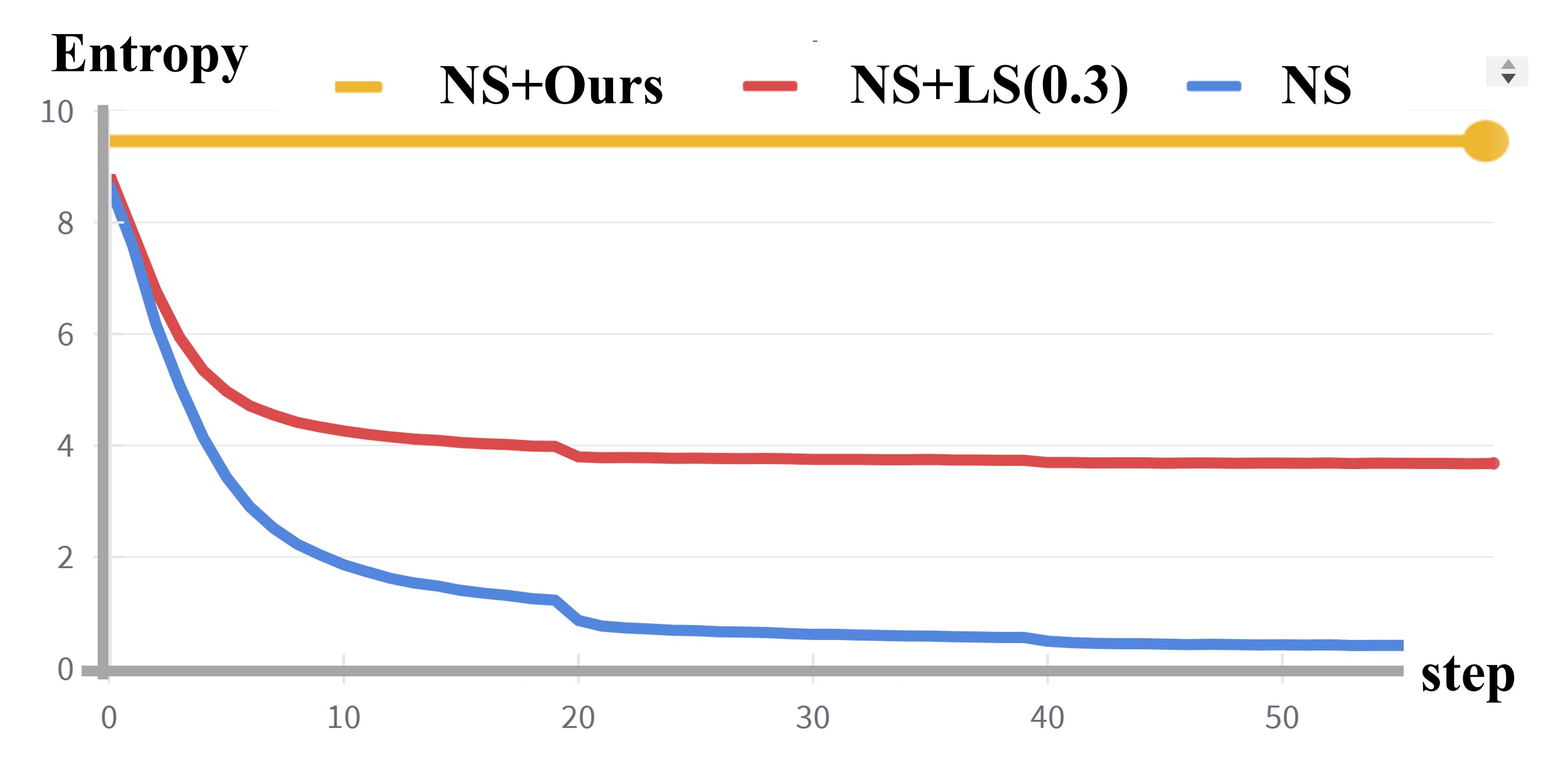}&
      \includegraphics[width=0.48\linewidth]{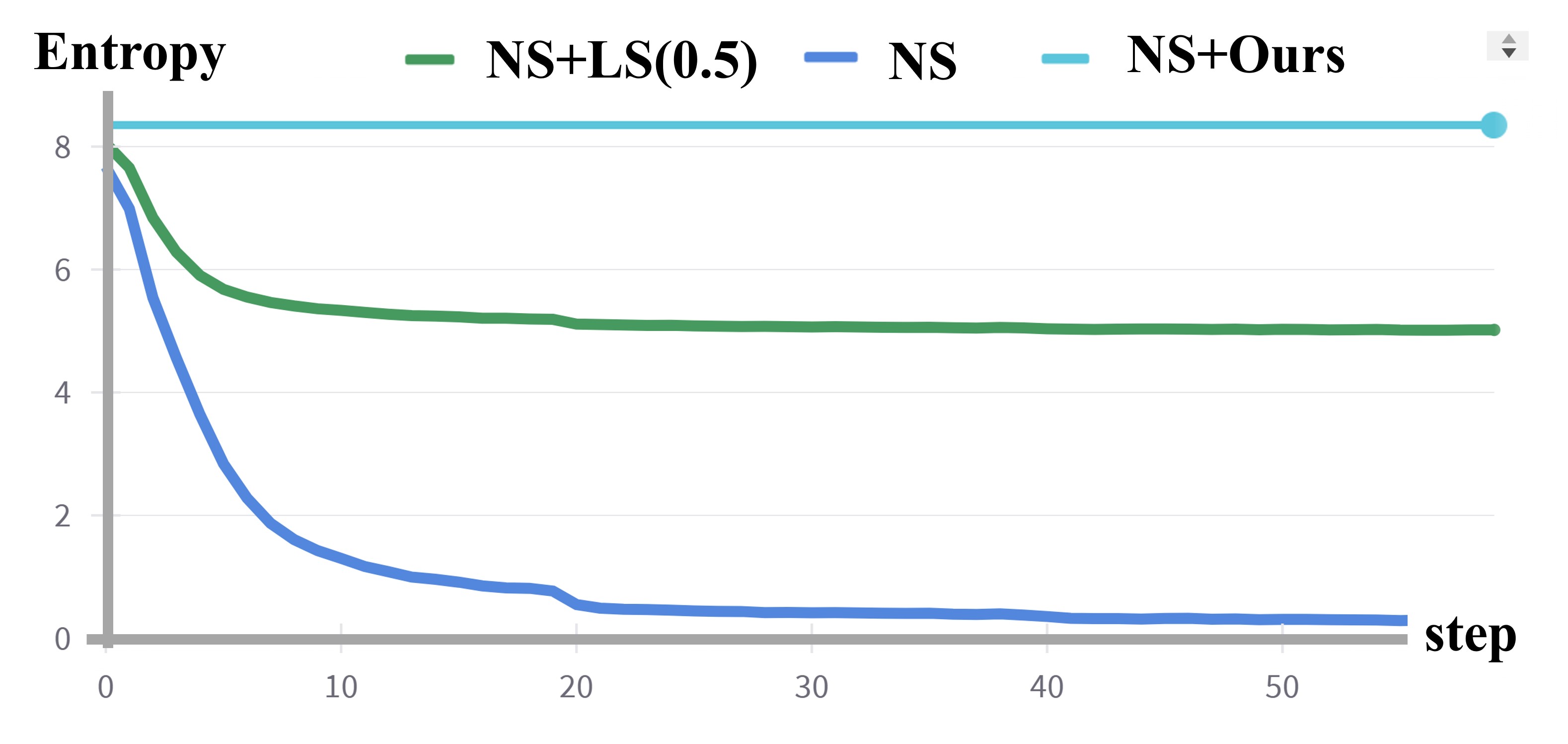}
    \end{tabular}
    \caption{%
      \textbf{Entropy variations during training} for NormSoftmax (NS), NormSoftmax+Label Smoothing (NS+LS), and our method, tracked across CUB, CAR, SOP, and ISC. }
    \label{fig:entropy_step}
  \end{subfigure}

   \caption{%
    (\textbf{a}) Comparison of Recall@1 and entropy curves for NS+Ours vs.\ NS+LS.  The Label Smoothing baseline (NS+LS) is indicated by a purple line, while our method (NS+Ours) is shown as blue markers. As $\alpha$ increases, (NS+LS) reaches a maximum entropy beyond which its Recall@1 begins to decline. In contrast, (NS+Ours) maintains even higher entropy levels and simultaneously achieves superior Recall@1 across all four datasets, demonstrating that our perturbation‐injection strategy can harness increased output uncertainty without sacrificing—and indeed while improving—retrieval performance. 
    (\textbf{b}) Entropy trajectories during training for NS, NS+LS, and our method across four benchmarks. The proposed method consistently maintains higher entropy throughout training compared to both baselines.}
  \label{fig:entropy_full}
\end{figure}

\begin{table}[h]
\centering
\caption{Recall@k performance for \textbf{NormSoftmax (NS), NormSoftmax with Label Smoothing (NS + LS), and NormSoftmax with our method (NS + Ours)}. Results were reported separately for ImageNet-1K and ImageNet-21K pre-trained Resnet50 models.}
\vspace{1mm}
\setlength{\tabcolsep}{7pt}
\renewcommand{\arraystretch}{1.2}
\begin{tabular}{l|l|cc|cc|cc|cc}
\toprule
\multirow{2}{*}{} &  & \multicolumn{2}{c|}{CUB} & \multicolumn{2}{c|}{CAR} & \multicolumn{2}{c|}{SOP} & \multicolumn{2}{c}{ISC} \\
& & R@1 & R@2 & R@1 & R@2 & R@1 & R@10 & R@1 & R@10 \\
\midrule
\multirow{3}{*}{\rotatebox{90}{\makecell{ImageNet \\ 1K}}} 
& NS & 66.2 & 76.7 & 84.2 & 90.7 & 79.9 & 91.1 & 91.5 & 97.8 \\
&  + LS & 67.1 & 77.7 & 84.8 & 90.7 & 79.2 & 90.3 & 91.1 & 97.7 \\
&  + \textbf{Ours} & \textbf{68.0} & \textbf{78.5} & \textbf{86.5} & \textbf{91.7} & \textbf{80.5} & \textbf{91.6} & \textbf{92.4} & \textbf{98.2} \\

\bottomrule
\end{tabular}
\label{table:LS_comparison}
\end{table}

\begin{table}[h]
\centering
\caption{Comparison with \textbf{regularization techniques} in terms of Recall@1. BB refers to the backbone,  baseline algorithm is Proxy Anchor, and \textit{Reg.} represents the regularization method.}
\label{table:regularization}
\vspace{1mm}
\setlength{\tabcolsep}{15pt}
\begin{tabular}
{l||ccc|ccc}
\toprule
Baseline &\multicolumn{6}{c}{PA} \\
\midrule
BB & \multicolumn{3}{c|}{BN-Inception} & \multicolumn{3}{c}{ResNet50} \\
\textit{Reg.} & \textit{-} & \textit{PS} & \textbf{\textit{Ours}} & - & \textit{Metrix} & \textbf{\textit{Ours}} \\\midrule
CUB & 68.4 & 69.2 & \textbf{69.3} & 69.7 & \textbf{71.0}  & 69.9 \\
CAR & 86.1 & \textbf{86.9} & \textbf{86.9} & 87.7 & \textbf{89.1}  & 88.9 \\
SOP & 79.1 & 79.8 & \textbf{80.2} & - & 81.3  & \textbf{81.5} \\
ISC & 91.5 & 91.9 & \textbf{92.1} & - & 91.9 & \textbf{92.0} \\
\bottomrule
\end{tabular}

\end{table}

\textbf{Comparison with Label Smoothing.}
Label Smoothing~\citet{szegedy2016rethinking} is a regularization technique that softens target labels by redistributing a portion of the probability mass uniformly across all classes. Formally, for a given true class $y$, the smoothed label is defined as:
\begin{equation}\label{eq:LS}
    q_c = 
    \begin{cases}
        1 - \alpha + \frac{\alpha}{C}, & \text{if } c = y \\
        \frac{\alpha}{C}, & \text{otherwise},
    \end{cases}
\end{equation}
where $\alpha$ is the smoothing parameter, and $C$ is the number of classes.
Unlike Label Smoothing, which uniformly raises entropy across all classes, our perturbation injection exploits the clustering of similar classes induced by the NC phenomenon. By applying Gaussian noise uniformly to the weights, semantically similar classes—closely positioned in the embedding space—experience greater changes in their relative ranking by cosine similarity. This preserves high entropy from NC-Init and promotes smoother decision boundaries, particularly between similar classes. Thus, our method maintains high entropy throughout training, leading to better generalization to unseen classes compared to uniform label smoothing.
 To evaluate their relative performance, we conducted experiments comparing these two approaches. Table~\ref{table:LS_comparison} confirms that NormSoftmax (NS) with our proposed method consistently outperforms two baselines (NS, and LS) across all datasets. Moreover, Fig.\ref{fig:entropy_step} shows that the entropy of the proposed method remains consistently high throughout training across all datasets. In contrast, the entropy of NS steadily decreases toward zero as training progresses, while NS+LS maintains higher entropy than NS but remains lower than that of the proposed method.

The Recall@1 performance on the CUB, CAR, SOP, and ISC datasets reveals that the proposed method consistently surpasses both NS and LS, highlighting its effectiveness in improving generalization while preserving robust feature structures.

Notably, for datasets with fewer classes, such as CUB and CAR, LS improves performance over NS. However, for datasets with a larger number of classes (SOP and ISC), adding LS results in a performance drop compared to the baseline. This is likely due to the influence of the LS hyperparameter $\alpha$, which diminishes as the number of classes increases, since $\alpha$ is divided by the class count $C$ in Eq. \eqref{eq:LS}.
The optimal $\alpha$ values (0.1, 0.3, 0.5, 0.7) were experimentally determined for LS. Additionally, the NS used in these experiments followed the same loss function as standard NS, but the experimental setup—including pooling type and embedding dimensions—was aligned with the PA framework, explaining the differences from the results in Table 1. For our method, all settings  remained identical to the baseline, except for the hyperparameters specific to our approach.

\textbf{Relationship Between Entropy and Performance.}

Fig.\ref{fig:entropy} compares Recall@1 performance and entropy for the proposed \colorbox{gray!20}{NS + Ours} and Label Smoothing (NS+LS) across the CUB, CAR, SOP, and ISC datasets. In this analysis, we varied the hyperparameters for each method—$\alpha$ hyperparameter for LS, and $\sigma$ for our method—to explore the relationship between entropy and performance.
It is evident that \colorbox{gray!20}{NS + Ours} consistently achieves higher performance while maintaining higher entropy compared to NS+LS.
The key distinction between our method and LS lies in the relationship between performance and entropy. While LS initially improves performance as entropy increases, this effect diminishes and eventually reverses beyond a certain point, as shown in Fig.\ref{fig:entropy}. This suggests that LS has a diminishing impact on performance once entropy becomes too high, likely due to its uniform smoothing applied indiscriminately across all classes.

In contrast, our method benefits from a maintenance of high entropy, leveraging the similarity relationships in the pre-trained model. This targeted approach improves generalization, as demonstrated by the consistent performance gains across all datasets in Fig.\ref{fig:entropy}. \textit{The high entropy in} \colorbox{gray!20}{NS + Ours} \textit{is not a uniform adjustment across all classes but  is instead guided by the model's internal similarity structure, allowing for a more targeted and effective preservation of entropy.} This mechanism enables \colorbox{gray!20}{NS + Ours} to maintain high performance even with sustained high entropy, unlike LS, which may suffer from over-smoothing and a subsequent drop in performance.
Fig.\ref{fig:entropy_step} tracks the evolution of softmax entropy over the course of training for each method. Across all datasets, our proposed NC-Init+PI maintains the highest entropy throughout training, with Label Smoothing (NS+LS) consistently ranking second.

These results emphasize the critical relationship between entropy and performance, showing that a carefully regulated maintenance of high entropy—rather than a uniform adjustment—enhances generalization and improves performance.

\begin{figure}[t]
  \centering
  \begin{minipage}[t]{0.40\columnwidth}
    \vspace{0pt} %
    \centering
    \includegraphics[width=\linewidth]{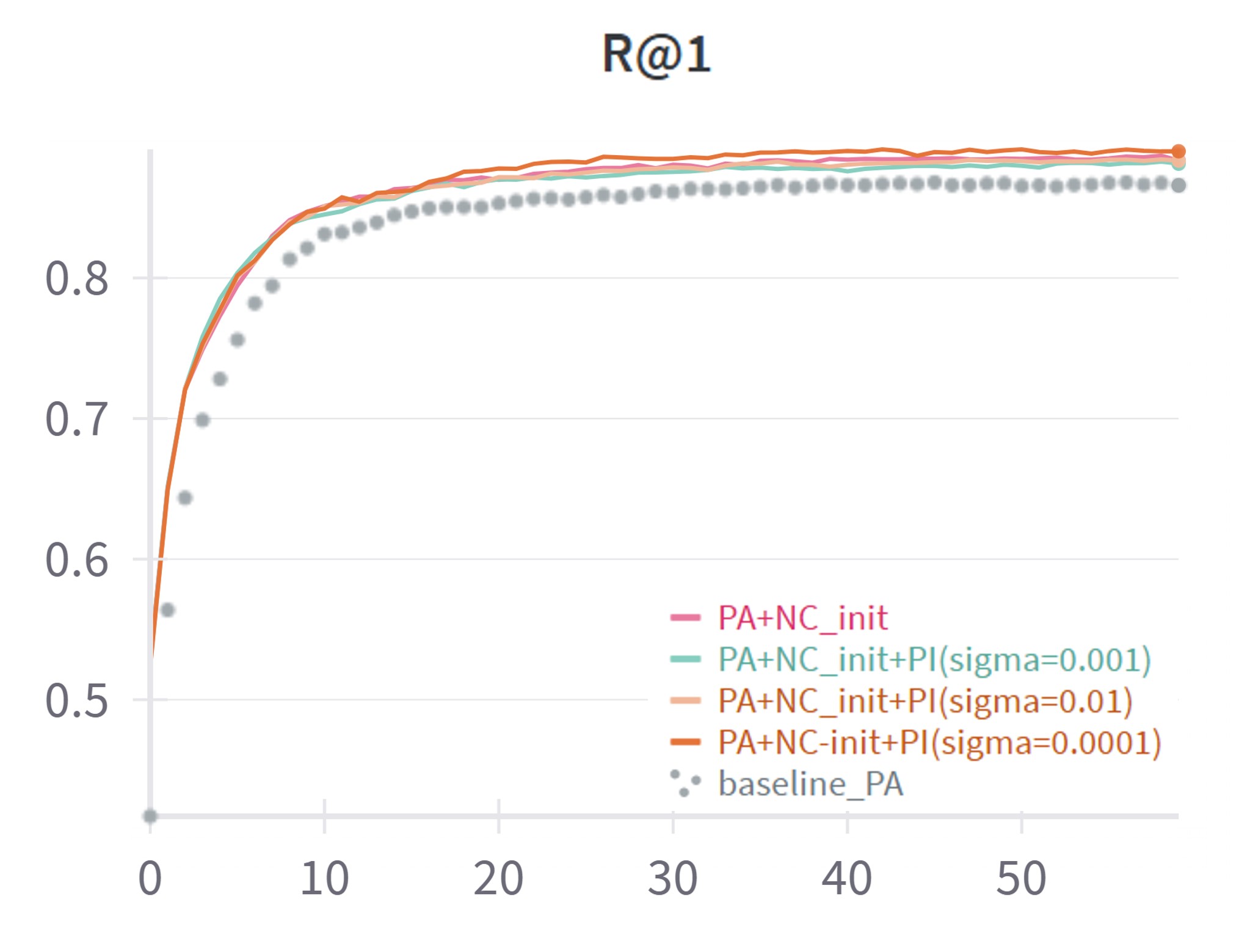}
    \captionsetup{type=figure}
    \caption{%
      \textbf{Warm‐up convergence} of Recall@1 on CAR. Gray dots: Proxy‐Anchor reaches 80\% by epoch 7; NC‐Init+PI by epoch 5.
    }
    \label{fig:car_convergence}
  \end{minipage}\hfill
  \begin{minipage}[t]{0.56\columnwidth}
    \centering
    \vspace{10mm} %
    \begin{tabular}{lccc}
      \toprule
       & R@1  & R@2  & R@4  \\
      \midrule
      CE               & 48.9 & 68.2 & 84.8 \\
      PA               & 50.3 & 69.7 & 85.4 \\
      \midrule
      PA+Ours ($\sigma$=1.0)  & 47.9 & 67.5 & 83.8 \\
      PA+Ours ($\sigma$=0.1)  & 52.2 & 71.2 & 85.9 \\
      PA+Ours ($\sigma$=0.01) & 53.9 & 72.6 & 86.4 \\
      PA+Ours ($\sigma$=0.001)& 53.7 & 71.9 & 86.6 \\
      PA+Ours ($\sigma$=0.0001)&50.5 & 70.0 & 85.6 \\
      \bottomrule
    \end{tabular}
    \vspace{8mm}
    \captionsetup{type=table}
    \caption{Recall performance under a simulated long‐tailed CIFAR‐10 split.}
    \label{tab:longtail_full}
  \end{minipage}
\end{figure}

\textbf{Comparison with Proxy Synthesis and Metrix.} 
Table~\ref{table:regularization} provides a detailed comparison with recent regularization techniques designed to improve generalization in DML. Proxy Synthesis (PS) uses mixup in the embedding space to generate synthetic samples, while Metrix extends mixup to the input, embedding, and feature levels for enhanced augmentation. Both methods were evaluated on a single backbone—PS with BN-Inception and Metrix with ResNet50. In contrast, our method was tested on both backbones, offering a more comprehensive evaluation.

Our method consistently outperforms PS across all datasets and backbones. While Metrix showed slightly better results on the CUB and CAR datasets, our method achieved superior performance on larger datasets like SOP and ISC, demonstrating its scalability. A potential explanation for this trend is that as the number of classes increases (\eg CUB: 100, CAR: 98, SOP: 11,318, ISC: 3,997), proxies in the embedding space become less orthogonal compared to smaller datasets. This increases the importance of geometric relationships between proxies for performance, and our method effectively captures and leverages these relationships.

Compared to these augmentation-based methods, our approach also offers favorable computational complexity.
Empirically, under identical settings (batch size 128 on an NVIDIA RTX 3090), our method requires only 2.93 s per training iteration—this measurement holds regardless of Gaussian noise injection, since noise adds neither memory nor time overhead at forward-pass. By contrast, PS requires 4.45 s per iteration (+52 \%) and Metrix 4.21 s (+44 \%). The sole extra computation in our pipeline is the one-time NC initialization of the classification head, which takes 8.1 s on CUB-200. Amortizing this cost over 2,820 total iterations (5,994 samples, 60 epochs, batch size 128) yields approximately 2.9 ms of overhead per iteration ($\approx$0.6 \% of the 2.93 s base time), an order of magnitude smaller than the per-iteration increases of PS and Metrix. Moreover, since class PCs can be computed once per pretrained model and dataset and stored, all subsequent runs incur zero initialization cost.

Despite its simplicity—relying on NC-Init and Gaussian noise injection—our approach achieves performance that matches or surpasses more advanced methods. Additionally, it demonstrates exceptional scalability to larger datasets and benefits significantly from leveraging pretrained models trained on larger datasets like ImageNet-21K. While methods such as PS and Metrix may also benefit from larger pretrained datasets, the performance difference between the reproduced PA results and our method (Table 1 in the main text) indicates that our improvements are not solely attributable to using a larger pretrained model but also stem from the inherent advantages of our approach.

\subsection{Analysis on Fast Convergence}\label{sec:fastconv}

Fig.\ref{fig:car_convergence} shows the Recall@1 on the CAR dataset over warm-up epochs for three configurations: Proxy-Anchor (gray dots), NC-Init + Proxy-Anchor, and NC-Init + PI + Proxy-Anchor with varying $\sigma$. While Proxy-Anchor is known for its rapid performance saturation—reaching 80\% Recall@1 by the 7th warm-up epoch—our NC-Init + PI configuration achieved the same threshold in just 5 epochs, effectively reducing warm-up time by over 25\%. This demonstrates that combining high-quality initialization through NC-Init with targeted perturbation not only preserves the fast convergence characteristics of Proxy-Anchor but also accelerates early performance gains—all without incurring any additional inference cost.

\subsection{Performance Evaluation Under Severe Class Imbalance}\label{sec:longtail}

Table~\ref{tab:longtail_full} contains the long-tailed CIFAR-10 results, demonstrating that our method remains effective even under severe class imbalance. Following prior work \citet{rangwani2022escaping}, we constructed a long-tailed split of CIFAR-10 by subsampling the dataset to include 5000, 2997, 1796, 1077, 645, 387, 232, 139, 83, and 50 examples per class. Odd-indexed classes (1, 3, 5, 7, 9) were used for training, while even-indexed classes (2, 4, 6, 8, 10) were reserved for testing. All models were based on a ResNet-18 architecture pretrained on ImageNet-1K.

Compared to standard Cross-Entropy (CE) and Proxy Anchor (PA), our PA + Ours variant achieved significantly higher Recall@1, Recall@2, and Recall@4 when the perturbation strength $\sigma$ was appropriately set.  In particular, $\sigma=0.01$ yields the best performance, with Recall@1 of 53.9\% (vs. 50.3\% for PA), Recall@2 of 72.6\% (vs. 69.7\%), and Recall@4 of 86.4\% (vs. 85.4\%). Performance degraded with both excessively large ($\sigma=1.0$) and very small ($\sigma=10^{-4}$) noise, highlighting that maintaining a moderate, bounded level of drift is essential for correcting class imbalance while preserving the underlying pretrained structure.

These findings confirm that our NC-Init + Perturbation scheme not only preserves the rich structural priors of the pretrained model but also introduces an appropriate degree of intra-class variability, thereby enhancing retrieval performance under skewed, real-world-like class distributions.

\section{Limitations}\label{sec:lim}
Dependence on Dataset Alignment: The effectiveness of NC-Init + PI varies with the degree of alignment between the pretraining and fine-tuning domains. In our experiments, we observe pronounced gains on CUB and CAR—datasets whose class vocabularies closely mirror those of ImageNet—whereas on more semantically distant or fine-grained benchmarks like SOP, improvements are markedly smaller. This pattern indicates that the value of preserving pretrained Neural-Collapse structure and injecting controlled perturbations depends critically on overlap and compatibility between source and target distributions. At the same time, the rise of increasingly large and general-purpose pretraining models—including vision–language hybrids—underscores the need for techniques that can capitalize on their rich, multi-modal representations. Extending NC-Init + PI to such heterogeneous backbones thus represents a promising avenue for future work.

\end{document}